\pdfoutput=1
\documentclass[preprint,12pt,number]{elsarticle}

\usepackage[T1]{fontenc}
\usepackage[utf8]{inputenc}
\usepackage[english]{babel}

\usepackage{lmodern}
\usepackage{amsmath,amssymb}
\usepackage{graphicx}
\usepackage{booktabs}
\usepackage[table]{xcolor}
\usepackage{siunitx}
\usepackage{subcaption}
\usepackage[section]{placeins}%
\usepackage{tabularx}
\usepackage{adjustbox}
\usepackage[hidelinks]{hyperref}
\usepackage[capitalise,noabbrev]{cleveref}
\usepackage{csquotes}

\graphicspath{{./}}

\newcommand{\figureorplaceholder}[3][\linewidth]{%
  \IfFileExists{#2.pdf}{%
    \includegraphics[width=#1]{#2}%
  }{%
    \fbox{\parbox[c][0.34\linewidth][c]{0.96\linewidth}{\centering
      \textbf{Figure not built yet:} \texttt{\detokenize{#2}.pdf}\\[0.4em]
      Run \texttt{#3}, then
      \texttt{./script/fetch\_figure.sh out/\detokenize{#2}.pdf}}}%
  }%
}

\biboptions{sort&compress}
\newcommand{\tableinlined}[2]{#1}
\crefformat{appendix}{#2#1#3}
\Crefformat{appendix}{#2#1#3}
\crefrangeformat{appendix}{#3#1#4 to~#5#2#6}
\crefmultiformat{appendix}{#2#1#3}{ and~#2#1#3}{, #2#1#3}{ and~#2#1#3}
\journal{ISPRS Open Journal of Photogrammetry and Remote Sensing}
\makeatletter
\def\ps@pprintTitle{\let\@oddhead\@empty\let\@evenhead\@empty
  \def\@oddfoot{\footnotesize\itshape Preprint submitted to \@journal\hfill}%
  \let\@evenfoot\@oddfoot}
\makeatother

\begin{document}

\begin{frontmatter}
\title{Sensor Pixels, Not Input Pixels: Planning Flight Altitudes for Thermal Person Detection from UAVs in Search and Rescue}

\author[ims]{Johannes B\"uttner\corref{cor1}}
\ead{johannes.buettner@hs-kempten.de}
\author[ims]{Bernd R. Pinzer}
\ead{bernd.pinzer@hs-kempten.de}

\cortext[cor1]{Corresponding author.}

\affiliation[ims]{organization={Institute for Machine Vision (IMS), Kempten
                                University of Applied Sciences},
                  addressline={Bahnhofstra{\ss}e 61},
                  postcode={87435},
                  city={Kempten},
                  country={Germany}}

\begin{abstract}
Thermal cameras on uncrewed aerial vehicles (UAVs) support search and rescue
(SAR) teams in finding missing persons. Object detectors increasingly
analyse the frames on board the aircraft. A higher altitude covers more ground but records
each person with fewer pixels, so the pixel requirement of the detector limits
the usable flight altitude. For thermal person detection this requirement has
not been separated from scene, illumination and optics. Windows of three sizes
are cropped from \num{6506} high-resolution thermal frames and resized to a
fixed detector input, so the ground sampling distance varies by a factor of up
to \num{3.2} while camera, optics and scene stay constant. Six detectors are
trained from scratch on each variant, split by recording sequence, and
compared at equal false alarms per ground area. The best-performing
detectors find at most \SIrange{73}{77}{\percent} of even large persons.
For the YOLO detectors, recall follows the pixels the sensor records on a person more closely than the
pixels that reach the detector. With loose matching, the best detectors find seven in ten persons
at a longest box edge of \numrange{15}{52} sensor pixels, with wide
intervals. A detector trained at another image scale needs up to
\SI{60}{\percent} more sensor pixels. Projected through current payloads, the requirement corresponds to a ground sampling
distance of about \SIrange{5}{10}{\centi\metre} and flight altitudes of roughly
\SIrange{45}{180}{\metre} for a person seen lengthwise. The focal length sets
this altitude, the pixel count of the sensor the ground coverage.
\end{abstract}

\end{frontmatter}

\section{Introduction}
\label{sec:intro}
Uncrewed aerial vehicles (UAVs) with thermal infrared cameras are increasingly used in
search and rescue (SAR) to find missing persons, because a person is often warmer than the
surrounding ground and stands out against
it~\citep{rudolHumanBodyDetection2008,bozic-stulicDeepLearningApproach2019,burkeRequirementsLimitationsThermal2019,buttnerHighresolutionThermalInfrared2026,zhang2025apdsurvey}.
That contrast is not guaranteed~\citep{medicLowContrastChallenge2024}. In
summer, sunlit ground can warm towards body temperature and the person blends
into the background.
Wherever a SAR team sets its flight altitude, it decides two quantities
that pull in opposite directions. The higher the aircraft, the wider
the strip of ground each pass covers, and the fewer pixels fall on a person
within it~\citep{lancaOptimalFlightSpeed2025}. The detector that screens the
images adds a limit of its own. Above some altitude it no longer finds enough
of the people in view, and that altitude depends on how much detail the
detector needs. Such limits have been observed since the first thermal UAV
systems~\citep{rudolHumanBodyDetection2008,burkeRequirementsLimitationsThermal2019,medicLowContrastChallenge2024}.

The question has become pressing as thermal payloads change. Thermal cameras
small enough for UAVs have become lighter and cheaper while keeping their
resolution~\citep{nguyenReviewModernThermal}. Their format long stayed at
\num{640}$\times$\num{512} pixels, as in the DJI Mavic 3T, Matrice 30T and
Matrice 4T and the Autel EVO II Dual
640T~\citep{djiMavic3TEnterprise2026,djiMatrice30T2026,djiMatrice4T2026,autelroboticsEVOIIDual2026}.
Gimbals such as the DJI Zenmuse H30T now offer
\num{1280}$\times$\num{1024} pixels~\citep{djiZenmuseH30T2026}. When a SAR team selects a payload, what matters is less the pixel count of
the camera than the flight altitude it allows and the ground it covers at that
altitude. What decides both is the number of sensor pixels
on a person~\citep{johnson1958analysis,vollmerhausen2003ttp}, which depends on the
camera format, the optics and the flight altitude.
Existing studies change resolution through the network input, which leaves the
recorded detail unchanged, or through the flight altitude, which changes scene,
illumination and atmosphere with it (\cref{sec:related}). Current literature lacks 
studies that isolate resolution in thermal person detection and translate these 
findings into practical choices for hardware and flight altitude. The
experiments below achieve this isolation by extracting three window sizes from
identical thermal frames and resizing them to a fixed detector input (\cref{sec:dataset}). The full 
\num{2048}$\times$\num{1536} frame and windows
of \num{1280}$\times$\num{1024} and \num{640}$\times$\num{512} pixels give
three pre-resize resolutions. After the resize to the detector input they are
called the full frame (downscaled by a factor of \num{3.2}), the large crop
(downscaled by a factor of \num{2}) and the native crop (not resized). Camera, optics, scene and input size stay fixed, and only the
number of sensor pixels behind each input pixel changes. The pixels the sensor
recorded on a person can therefore be told apart from the pixels that reach
the detector. Once a baseline requirement is established in sensor pixels, 
it can be translated into a maximum flight altitude via the camera's focal 
length and pixel pitch (\cref{sec:method,sec:results}), while the total
pixel count dictates the coverage width. The experiments address three
research questions.
\begin{enumerate}
  \item[\textbf{RQ1}] How many sensor pixels on a person does a detector need
        to find seven in ten persons, how high is the recall it reaches at
        most, and does the number change when the frame is downscaled by a
        factor of up to \num{3.2} before detection?
  \item[\textbf{RQ2}] How much does the required number of sensor pixels on a
        person depend on the detector architecture, on the image scale the
        detector was trained on, on the overlap a prediction needs to count
        as a detection and on the false-alarm budget?
  \item[\textbf{RQ3}] What flight altitude and coverage width does the
        requirement project for current thermal UAV cameras, and how firm is
        that projection?
\end{enumerate}

\section{Related Work}
\label{sec:related}

\paragraph{Isolating resolution as an experimental variable}
Prior resolution studies do not separate recorded sensor detail from detector
input size and scene conditions. Resizing the network
input~\citep{ghasemiImprovingPerformanceObject2023,saponara2022resizing,liu2020hrdnet}
or applying super-resolution~\citep{haris2021tdsr,hantonSuperresolutionInfraredImages2010}
leaves the recorded sensor detail unchanged. Multi-altitude flight
trials~\citep{lancaOptimalFlightSpeed2025,ye2025codrone,sun2024evd4uav,berndtACCURACYYOLOV8CNNREGARDING2023,yang2024gsddet}
vary detail physically, but scene, illumination and atmosphere change between
passes. Downsampling a single capture~\citep{shermeyerEffectsSuperResolutionObject2019,clarkInvestigatingResolutionPerformanceTradeoff2023}
fixes the scene at a constant field of view, whereas cropping windows of three
sizes before resizing to a common input (\cref{sec:dataset}) holds camera,
scene and input size fixed while varying the field of view and effective ground
sampling distance. Because detectors lose accuracy outside their training
scale distribution~\citep{singh2018snip}, each detector is trained on its own
pre-resize resolution.

\paragraph{From sensor pixels on a person to flight altitude}
Sensor-performance models such as Johnson's criteria~\citep{johnson1958analysis}
and the targeting task performance metric~\citep{vollmerhausen2003ttp} tie
recognition by human observers to the number of pixels across the object,
known in that literature as pixels on target, whereas
limits for automatic thermal detectors have been measured only empirically for
specific camera-and-altitude
pairs~\citep{rudolHumanBodyDetection2008,burkeRequirementsLimitationsThermal2019,medicLowContrastChallenge2024,lancaOptimalFlightSpeed2025,dumencicExperimentalValidationUAV2025}.
Expressing the detector threshold in sensor pixels instead allows the same
requirement to be projected to the flight altitude and coverage width of any
thermal payload via its focal length, pixel pitch and sensor format
(\cref{sec:altitude}).

\paragraph{Thermal SAR datasets and detector comparison}
Aerial SAR person detection~\citep{zhang2025apdsurvey,martinezesteso2025maritime,bozic-stulicDeepLearningApproach2019}
requires high-resolution thermal captures to extract smaller sensor formats
without upsampling. AIResQ~\citep{buttnerHighresolutionThermalInfrared2026}
provides \num{2048}$\times$\num{1536} frames, unlike lower-resolution sets such
as HIT-UAV~\citep{suo2023hituav} or POP~\citep{song2025pop}. Unlike pretrained
comparisons~\citep{ulmameiHumanDetectionUAV2025}, all six detectors are
evaluated with one scorer~\citep{Huang2017}, trained from
scratch~\citep{he2019rethinking,hong2024fromscratch} to avoid scale and domain
transfer bias from RGB pretraining~\citep{yu2020scalematch}, and reported across
seeds~\citep{bouthillierAccountingVarianceMachine2021,picard2021seed}.

\paragraph{Small-object remedies and operational evaluation}
Persons at SAR altitudes fall into the small-object
regime~\citep{Cheng2023,nikoueiSmallObjectDetection2025,mirirekavandiTransformersSmallObject2025,lin2014coco}.
Tiling, oversampling and small-object
architectures~\citep{unelPowerTilingSmall2019,Akyon2022,zhangAdaptiveSlicingAidedHyper2023,kisantalAugmentationSmallObject2019,zhouUAVDETREnhancedRTDETR2025,qiLFDETRLaplacianFrequency2026,liDroneDINOHeterogeneousRouted}
alter how much recorded detail reaches the detector and are excluded to keep
that detail unconfounded (\cref{sec:models}). Because aggregate mAP does not
set a flight ceiling~\citep{pyrro2021rethinking}, evaluation measures the
required person size at fixed budgets of false alarms per image~\citep{dollar2012pedestrian}
and varied matching thresholds (\cref{sec:evaluation}).

\section{Dataset Generation}
\label{sec:dataset}
\begin{figure}[htbp]
	\centering
	\includegraphics[width=\linewidth]{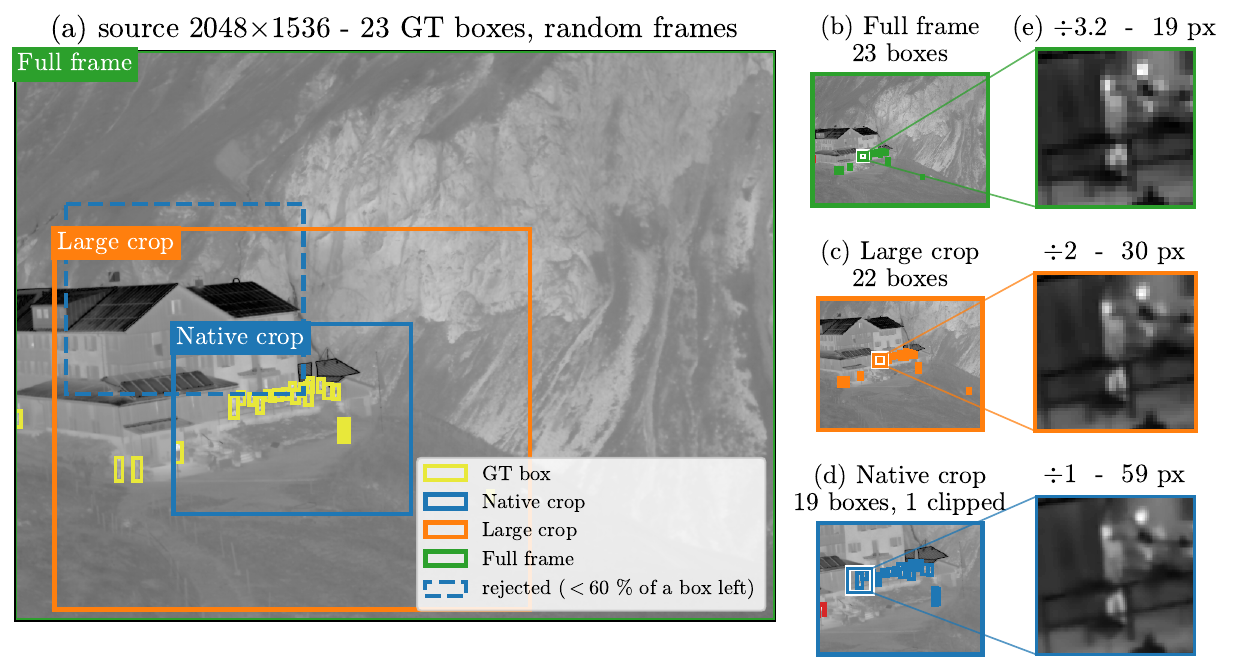}
	\caption{\textbf{How the datasets are generated.} Crop at a uniformly random
		position, then resize to the common input.
		\textbf{(a)}~source with its \num{23} ground-truth boxes and
		the three frames. The dashed one was rejected for clipping a box
		below \SI{60}{\percent} of its area. \textbf{(b--d)}~the three crops
		before the resize, printed at equal size and ordered from the source downwards.
		The full frame is the whole source. \textbf{(e)}~the same person from each
		\emph{stored} image, all printed at the same size, with a box height of \num{19},
		\num{30} and \num{59} input pixels. The boxed patch in each crop is what (e)
		magnifies and the lines join the two. It is the same ground in all
		three, \num{96} source pixels across, so it fills
		\SI{4.7}{\percent}, \SI{7.5}{\percent} and \SI{15}{\percent} of the
		frame width. The two smaller frames are drawn concentrically. In the pipeline each variant draws its position independently.}
	\label{fig:crop-scheme}
\end{figure}

\begin{figure}[htbp]
  \centering
  \includegraphics[width=\linewidth]{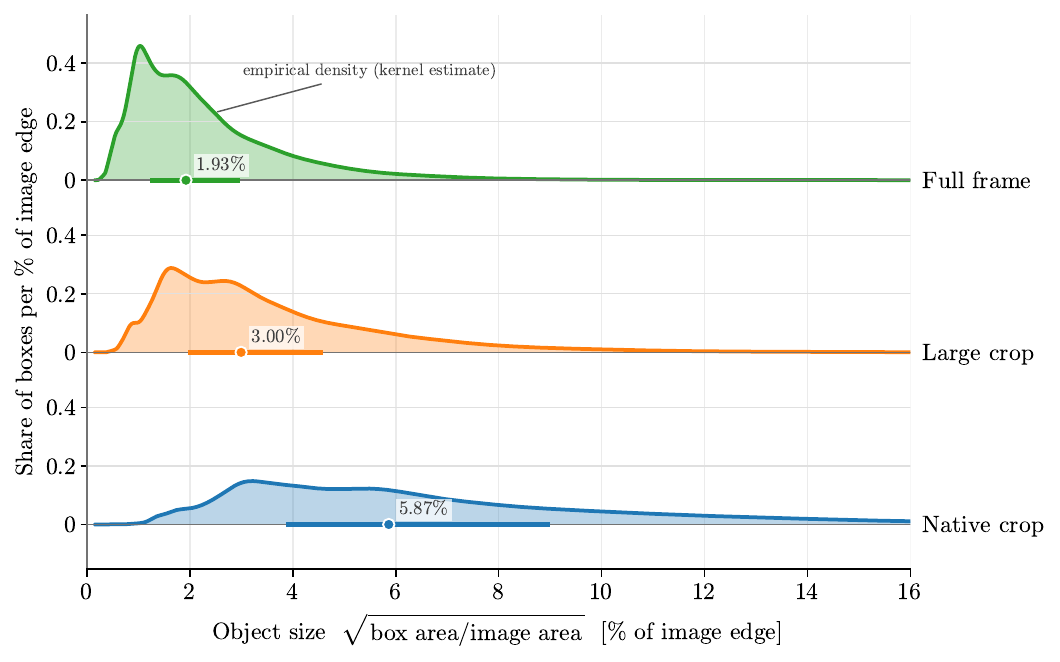}
  \caption{\textbf{Distribution of relative object size per pre-resize resolution,
           over the entire dataset}. The full frame is on
           top, the crops below it in order of decreasing detail, each on its
           own zero line. Every triple of numbers runs in that same order.
           The curve is a kernel density estimate taken on $\log_{10}(\text{size})$ and transformed to this linear axis, and each area is one. Point and bar give the median, annotated, and the
           interquartile range. The density axis repeats on every baseline and
           reads as a share of boxes per percentage point of object size. The
           axis is cut at \SI{16}{\percent}. Beyond it lie \SI{4.9}{\percent}
           of the native crop boxes and \SI{0.5}{\percent} of
           each finer variant. Between the first and the ninety-ninth
           percentile the three share the band \SIrange{1.5}{8.9}{\percent},
           holding \SI{64}{\percent}, \SI{84}{\percent} and \SI{73}{\percent}
           of their boxes.}
  \label{fig:dataset-sizes}
\end{figure}

The datasets are derived from the high-resolution frames of the AIResQ thermal
infrared dataset~\citep{buttnerHighresolutionThermalInfrared2026}, in which a
single class \enquote{person} is annotated. All \num{6506} frames were captured
at \num{2048}$\times$\num{1536} pixels, with the same VarioCAM\textregistered
HD research 900~\citep{infratecgmbhVarioCAMHDHead2024} camera. The camera's
microbolometer has \num{1024}$\times$\num{768} elements at a pitch of
\SI{17}{\micro\metre}. An optomechanical MicroScan shifts the image by half an
element along each axis and so samples the scene on a
\num{2048}$\times$\num{1536} grid, the format of every frame. The three
pre-resize resolutions are obtained from this single capture resolution by
cropping, with the full frame as the limiting case. The two smaller variants
are windows of \num{1280}$\times$\num{1024} and \num{640}$\times$\num{512}
pixels within the frame, the native thermal formats of the Zenmuse
H30T~\citep{djiZenmuseH30T2026} and of the DJI Mavic 3T and Matrice
30T~\citep{djiMavic3TEnterprise2026,djiMatrice30T2026}. Every crop is then
resized with Lanczos resampling to \num{640}$\times$\num{480} pixels for the
\num{4}:\num{3} frame and \num{640}$\times$\num{512} pixels for the two
\num{5}:\num{4} windows, which preserves the aspect ratio of the persons. The two windows are the large crop
and the native crop of the introduction, and the native crop reaches the
detector without a resize.
\Cref{fig:crop-scheme} shows both steps on one frame and why they are
distinct. The crop sets the field of view, and with it the object's size relative to the
frame. The resize sets the pixel scale, and with it the object's absolute
extent in input pixels. Only the second step costs recorded detail. The crop changes which part of the
scene is in frame, but a person inside the window keeps every pixel the sensor
recorded. The resize is where those pixels are given up. The person in
\cref{fig:crop-scheme}e is \num{59} sensor pixels tall in the source and reaches the
detector unchanged from the native crop, but as \num{19}
input pixels from the full frame. Relative object size is invariant under the
resize, so \cref{fig:dataset-sizes} reflects the crop alone. The window is
placed at a uniformly random position. A box whose centre falls outside it is
dropped, and a box clipped to below \SI{60}{\percent} of its area rejects the
position, which is then drawn again. Boxes cut by the frame border make up
\SI{2.3}{\percent} of the training boxes for the full frame and
\SI{12.2}{\percent} for the native crop. Crops are drawn
until a variant holds as many ground-truth boxes as the source set, so the
three are matched on the number of ground-truth boxes and not of frames.

A window without any person is kept as an empty frame, and those placements
are where the background share of the smaller variants comes from
(\cref{fig:dataset-background}). The variants hold \num{10893}, \num{10895}
and \num{10893} ground-truth boxes. The frames of one recording sequence were
captured \SI{10}{\second} apart and show the same persons in the same scene.
Whole sequences are therefore assigned to training, validation and test, per
seed in the proportions \SIlist{80;10;10}{\percent}, and all crops of a frame
follow its sequence. The assignment is drawn once from the full frame dataset
and applied to all three pre-resize resolutions, so validation and test show
the same sequences in every variant of a seed. A test split holds
\numrange{19}{28} sequences and between \num{795} and \num{1187} ground-truth
boxes across the nine variant-and-seed cells. \Cref{sec:app-split} compares
the results with an earlier split that assigned single frames.

\FloatBarrier
\section{Method}
\label{sec:method}

\subsection{Models and Training}
\label{sec:models}
Six detectors are trained on each pre-resize resolution, chosen to span the
standard taxonomy. Four are one-stage detectors
(YOLOv8m~\citep{jocher2023ultralytics},
YOLO26m~\citep{jocherUltralyticsYOLO26Unified2026},
RetinaNet~\citep{linFocalLossDense2020},
FCOS~\citep{tianFCOSFullyConvolutional2019}), one is a two-stage detector (Faster
R-CNN~\citep{renFasterRCNNRealTime2017}) and one is a detection transformer
(RT-DETR-L~\citep{zhaoDETRsBeatYOLOs2023}). RetinaNet, Faster R-CNN and FCOS
share a ResNet-50 backbone~\citep{heDeepResidualLearning2016} with a feature
pyramid network~\citep{linFeaturePyramidNetworks2017}. All detectors are
trained from randomly initialised
weights~\citep{he2019rethinking,hong2024fromscratch}, so the comparison does
not depend on how well COCO pretraining transfers to thermal imagery. Every
configuration is repeated on three seeds, and within a seed all detectors are
tested on the same split. Optimiser, learning rate and augmentation follow the
established recipe of each detector family (\cref{tab:training}), because
training from scratch requires regularisation matched to the architecture and
forcing a minimal common recipe would undertrain the YOLO and transformer
models. Within each detector the recipe is identical across the full frame, the large crop
and the native crop, so the comparison across pre-resize resolutions is
unaffected, while differences between families reflect detector and training
recipe as deployed together.

\begin{table}[htbp]
  \centering
  \small
  \caption{\textbf{Training recipe per detector family.} Shared by all six are
           data, splits and seeds, random initialisation and a
           \num{640}-pixel input. The epoch count is the training setting,
           and early stopping can end a run before it.}
  \label{tab:training}
  \begin{tabularx}{\linewidth}{l >{\raggedright\arraybackslash\hsize=1.03\hsize}X
                    >{\raggedright\arraybackslash\hsize=0.85\hsize}X
                    >{\raggedright\arraybackslash\hsize=1.12\hsize}X}
    \toprule
    & YOLOv8m, YOLO26m & RT-DETR-L & RetinaNet, Faster R-CNN, FCOS \\
    \midrule
    Framework       & Ultralytics & Ultralytics & torchvision \\
    Epochs          & \num{300}, early stopping after \num{150} without
                      improvement
                    & as left & as left \\
    Optimiser       & SGD, momentum \num{0.937} & AdamW & SGD, momentum \num{0.9} \\
    Learning rate   & \num{0.01} & \num{1e-4} & \num{0.02} \\
    Schedule        & \num{5} warm-up epochs, cosine to \SI{1}{\percent}
                    & \num{10} warm-up epochs, cosine to \SI{1}{\percent}
                    & \num{3} warm-up epochs, cosine to \SI{1}{\percent} \\
    Weight decay    & \num{5e-4} & \num{5e-4} & \num{1e-4} \\
    Batch size      & \num{16} & \num{16} & \num{32} \\
    Mixed precision & yes & no & yes \\
    Augmentation    & mosaic, scale \SI{\pm 50}{\percent}, rotation
                      \SI{\pm 5}{\degree}, flip, brightness \SI{\pm 10}{\percent}
                    & as left, without mosaic
                    & flip, brightness \SI{\pm 10}{\percent} \\
    Model selection & mAP$_{50:95}$, every epoch
                    & as left
                    & mAP$_{50}$, every \num{5} epochs \\
    \bottomrule
  \end{tabularx}
\end{table}

\begin{figure}[htbp]
  \centering
  \includegraphics[width=0.8\linewidth]{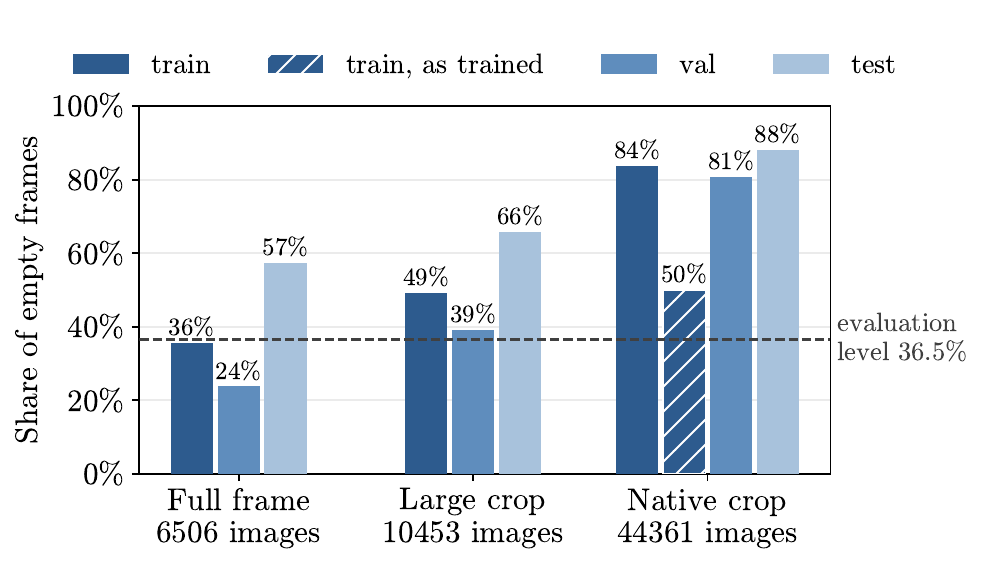}
  \caption{\textbf{Share of empty (person-free) frames per pre-resize resolution and
           split, over the entire dataset}. The split shown is that of
           seed~40. The hatched bar is the \SI{50}{\percent} the
           native crop training split is subsampled to. The
           dashed line marks \SI{36.5}{\percent}, the share of the full frame
           without subsampling and the share every \emph{test} split is
           subsampled to (\cref{sec:operating-point}).}
  \label{fig:dataset-background}
\end{figure}

The smaller the crop window, the more often it lands on ground with nobody on
it (\cref{fig:dataset-background}). For seed~\num{40}, the original training split of the native crop is \SI{83.8}{\percent} empty, against
\SI{49.2}{\percent} and \SI{35.7}{\percent} for the large crop
and the full frame. To shorten training, the empty frames of the native crop are
subsampled to a \SI{50}{\percent} share, which reduces the training split by a
factor of \num{3.1}. All six detectors are trained on the subsampled native
crop split. On an earlier split, the subsampling changed mAP$_{50}$ little but
the recall on the smallest persons at the operating point clearly
(\cref{sec:app-background}).

\FloatBarrier
\subsection{Evaluation}
\label{sec:evaluation}
All six detectors are scored by one implementation and not by the scorer of
their framework, and aggregate accuracy is reported in
\cref{sec:app-accuracy}. The results rest on the size a person must have for a
detector to come close to the highest recall it reaches at all, at a fixed
number of false alarms per ground area.
\label{sec:operating-point}

\paragraph{Size measure} Object size $s$ is the square root of the box area
divided by the geometric mean $\sqrt{w_{\mathrm{img}} h_{\mathrm{img}}}$ of the
frame, in percent. The geometric mean treats the \num{4}:\num{3} and the
\num{5}:\num{4} frames alike, and the ratio is unchanged by the resize. Equal
$s$ therefore means an equal share of the frame for every pre-resize
resolution and an equal size on the detector input within
\SI{3.3}{\percent}. The recall curves are plotted versus $s$. The figures in the
main text show the longest box edge instead, and the results report the
required size as the longest box edge on the sensor, $h_{\mathrm{req}}$,
which \cref{sec:altitude} derives from $s$.

\paragraph{Matching and false alarms} A prediction counts as a detection when
it overlaps a ground-truth box at $\text{IoU} \geq \num{0.1}$, and a prediction
without such a match is a false alarm. Recall is the share of ground-truth
boxes that are detected. In a search it is the share of the persons in view
that the detector reports. The criterion is loose on purpose, because the
searched persons are small. A box nine input pixels long and four wide that is
displaced by two pixels across its width falls to an IoU of \num{0.33}. Under
the common criterion of $\text{IoU} \geq \num{0.5}$ the person would count as
missed and the prediction as a false alarm, although a search needs the
person found and not the box placed. A detection therefore means that a
prediction marks the person, not that its box is accurate. The required size
is also reported at $\text{IoU} \geq \num{0.25}$ and
$\text{IoU} \geq \num{0.5}$ (\cref{tab:requirement}).

\paragraph{Operating point} A search team plans and reviews an area, not a
number of frames. The three pre-resize resolutions stand for cameras that
cover different ground per frame, and a camera with a smaller footprint needs
more frames for the same area, each adding its false alarms. The false-alarm
budget is therefore set per ground area. For each detector and pre-resize
resolution the confidence threshold is the lowest at which the false alarms
stay within three per ground area of a full frame, with the three seeds pooled.
A large crop shows \SI{41.7}{\percent} of that area and a native crop
\SI{10.4}{\percent}, so they may carry \num{1.25} and \num{0.31} false
alarms per image. A budget per image would grant the native crop ten times as
many false alarms per unit of ground as the full frame, and
\cref{sec:rq2} reports it for comparison. The
false alarms are counted on a test split whose empty-frame share is
subsampled to \SI{36.5}{\percent}, the share of the full frame dataset as a
whole, or left unchanged where a split holds fewer empty frames (full frame,
seed~\num{41}, \SI{29.4}{\percent}). Without the subsampling a pre-resize
resolution would be judged by how much background it carries. No frame with a
person is removed, so recall is unaffected. The threshold is set on the test
split and describes each detector at a fixed budget, not a threshold fixed in
advance. The budget of three false alarms per full frame is an assumption about
what an operator can review. Of the budgets of \numlist{1;2;3;5} false alarms
per full-frame area, only two and three let every cell of YOLOv8m, YOLO26m and
RT-DETR-L reach the target recall below, and three is the larger of the two
and keeps the ceilings further above the target
(\cref{sec:app-fp-sensitivity}). \Cref{tab:requirement} also reports the
requirement at one false alarm per full-frame area and at three per image,
and \cref{sec:app-fp-sensitivity} varies the budget in four steps.

\paragraph{Required size} A cell is one detector at one pre-resize
resolution, with its three seeds pooled. For each cell a logistic curve
$R(s) = c\,\sigma(\beta_0 + \beta_1 \log s)$ is fitted by maximum likelihood to
whether each ground-truth box is found at the operating point. The ceiling $c$
is the recall the curve approaches for large persons. It is fitted and not
fixed at one, because no detector comes close to a recall of one even on the
largest persons. The required size $p_{\mathrm{req}}$ is the size $s$ at which
the curve reaches a recall of \num{0.7}, the size from which a detector finds
seven in ten persons. A recall of \num{0.7} is the highest multiple of
\num{0.1} that YOLOv8m, YOLO26m and RT-DETR-L reach on every pre-resize
resolution, because their ceilings lie between \num{0.73} and \num{0.77}. The
target lies below the ceilings of YOLOv8m, YOLO26m
and RT-DETR-L, at \SIrange{91}{96}{\percent} of them. The curves flatten
there, so the crossing moves far with a small change of the curve, and the
intervals are wide. No cell reaches a recall of \num{0.8} at the chosen
matching criterion, not even with ten false alarms per full-frame area. The
ceiling itself is reported as a result of its own. The fit bounds $c$ from
below at \num{0.5}. A cell whose ceiling lies on that bound or below the
target, or whose curve reaches the target only outside the observed sizes,
has no $p_{\mathrm{req}}$. In a bootstrap replicate whose ceiling stays below
the target the crossing is missing, and the interval is taken over the
remaining replicates, so it understates the uncertainty of cells whose ceiling
lies close to \num{0.7}.

\paragraph{Intervals} All intervals are \SI{95}{\percent} cluster bootstrap
intervals over \num{1000} replicates. The clusters are recording sequences and
not single frames. The frames of a sequence were recorded \SI{10}{\second}
apart and show the same persons in the same scene, and all crops of a frame
belong to its sequence. Pooled over the three seeds, the test splits of a
pre-resize resolution hold \num{72} sequences, and the intervals are wide
accordingly.

\FloatBarrier
\subsection{From Required Size to Ground Sampling Distance and Altitude}
\label{sec:altitude}
\begin{figure}[htbp]
  \centering
  \includegraphics[width=\linewidth]{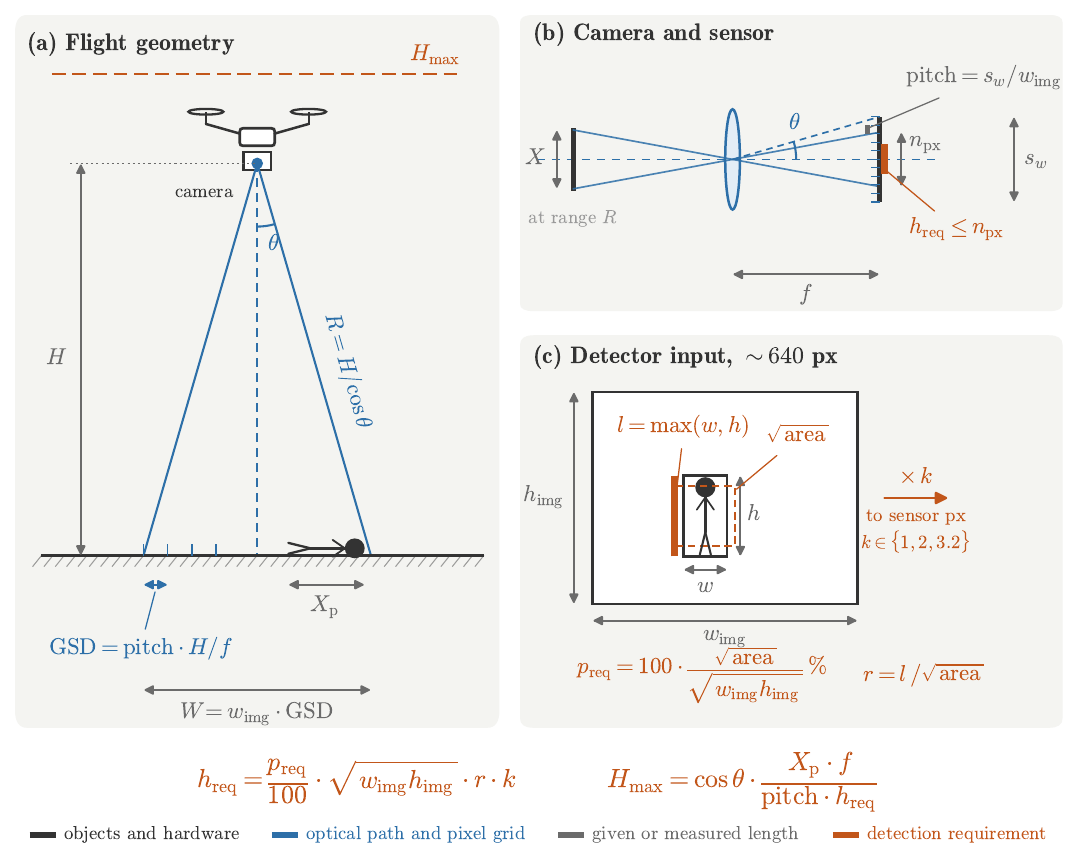}
  \caption{\textbf{Symbols of \cref{sec:altitude}, drawn in the geometry they
      describe.} (a) The flight situation, with the camera at altitude $H$
      above a person lying at the long image edge. (b) A cut along that edge
      through lens and sensor. (c) The detector input with one ground-truth
      box. Below the panels stand \cref{eq:hreq} on the left and
      \cref{eq:altitude} on the right, and under them the colour key that
      groups the symbols by role. Angles are to scale, distances are not.}
  \label{fig:notation}
\end{figure}

The required size becomes a flight parameter through the pinhole projection.
A person of extent $X_{\mathrm{p}}$ at range $R$, oriented perpendicular to the
optical axis, spans $f X_{\mathrm{p}} / (R \cdot \text{pitch})$ pixels, where
$f$ is the focal length and the pitch is the spacing of the detector elements.
Off the optical axis the range exceeds the altitude. At the middle of the long
image edge $R = H / \cos\theta$ with $\tan\theta = (s_w/2)/f$ for a sensor of
width $s_w$. The detector needs at least $h_{\mathrm{req}}$ pixels on the
person, so the greatest altitude that still delivers them up to the edge of
the frame is
\begin{equation}
  H_{\max} \;=\; \cos\theta \cdot
                 \frac{X_{\mathrm{p}} \cdot f}
                      {\text{pitch} \cdot h_{\mathrm{req}}}.
  \label{eq:altitude}
\end{equation}
Looking straight down, one pixel covers
$\mathrm{GSD} = \text{pitch} \cdot H / f$ of ground and a frame of
$w_{\mathrm{img}}$ pixels spans $W = w_{\mathrm{img}} \cdot \mathrm{GSD}$. At
the altitude of \cref{eq:altitude},
\begin{equation}
  \mathrm{GSD}_{\max} \;=\; \cos\theta \cdot
                            \frac{X_{\mathrm{p}}}{h_{\mathrm{req}}},
  \qquad
  W_{\max} \;=\; w_{\mathrm{img}} \cdot \mathrm{GSD}_{\max}.
  \label{eq:coverage}
\end{equation}
Focal length and pitch cancel in both. The optics decide how high the UAV can
fly for a given requirement, and the number of pixels across the sensor
decides how much ground the camera covers there. \Cref{fig:notation} places the symbols in the geometry
they describe.

The extent of a person is taken to be the body length,
$X_{\mathrm{p}} = \SI{1.70}{\metre}$, as for a person lying below the camera
or standing and seen obliquely, as in the data. Seen from directly above, the
longest box edge is the shoulder width of about \SI{0.50}{\metre}, and every
altitude shrinks by a factor of \num{3.4}. $X_{\mathrm{p}}$ is the strongest
single assumption of the chain. For the recording camera
($s_w = \SI{17.4}{\milli\metre}$, $f = \SI{30}{\milli\metre}$) the edge angle
is $\theta = \SI{16.2}{\degree}$ and $\cos\theta = \num{0.960}$.

What the experiments
measure is not $h_{\mathrm{req}}$ directly. $p_{\mathrm{req}}$ is a percentage
of $\sqrt{w_{\mathrm{img}} h_{\mathrm{img}}}$ on a downscaled input, and three
conversions take it to sensor pixels. The geometric mean of the frame returns
$\sqrt{\text{area}}$ in input pixels, the measured ratio
$r = l / \sqrt{\text{area}}$ of the boxes turns that into the longest box edge
$l$, and the downscale factor $k$ of the variant, \num{3.2}, \num{2} and \num{1}
for the full frame, the large crop and
the native crop, returns every measurement to the one sensor grid
of the captures. Together,
\begin{equation}
  h_{\mathrm{req}} \;=\; \frac{p_{\mathrm{req}}}{100}
                         \cdot \sqrt{w_{\mathrm{img}} h_{\mathrm{img}}}
                         \cdot r \cdot k .
  \label{eq:hreq}
\end{equation}
\Cref{sec:app-conversion} gives the reasons behind each conversion.
\Cref{fig:recall-vs-sensor-px} counts the same quantity box by box, as the
longest edge of every ground-truth box times $k$, and needs no mean ratio $r$.
The two routes differ for elongated boxes such as a lying person. A curve in
\cref{fig:recall-vs-sensor-px} therefore crosses the target close to
$h_{\mathrm{req}}$ but not exactly at it.

A sensor pixel in $h_{\mathrm{req}}$ is a
pixel of the \num{2048}$\times$\num{1536} MicroScan grid. It is sampled every
\SI{8.5}{\micro\metre} but integrated over a \SI{17}{\micro\metre} element, so
it carries less detail than a physical pixel of that spacing would. Other
cameras are read with each pixel of $h_{\mathrm{req}}$ taken as one of their
physical pixels, and the recording camera at the pitch of its
\SI{17}{\micro\metre} elements. \Cref{eq:altitude} carries the number of
pixels on a person and nothing else. Atmospheric attenuation, thermal
contrast, motion blur and the noise and modulation transfer of a different
camera do not enter. The altitudes below are therefore projections and not
bounds, and they can err in either direction.

\FloatBarrier
\section{Experiments and Results}
\label{sec:results}

\subsection{Sensor Pixels versus Detector Input Pixels}
\label{sec:rq1}

\begin{figure}[htbp]
	\centering
	\includegraphics[width=\linewidth]{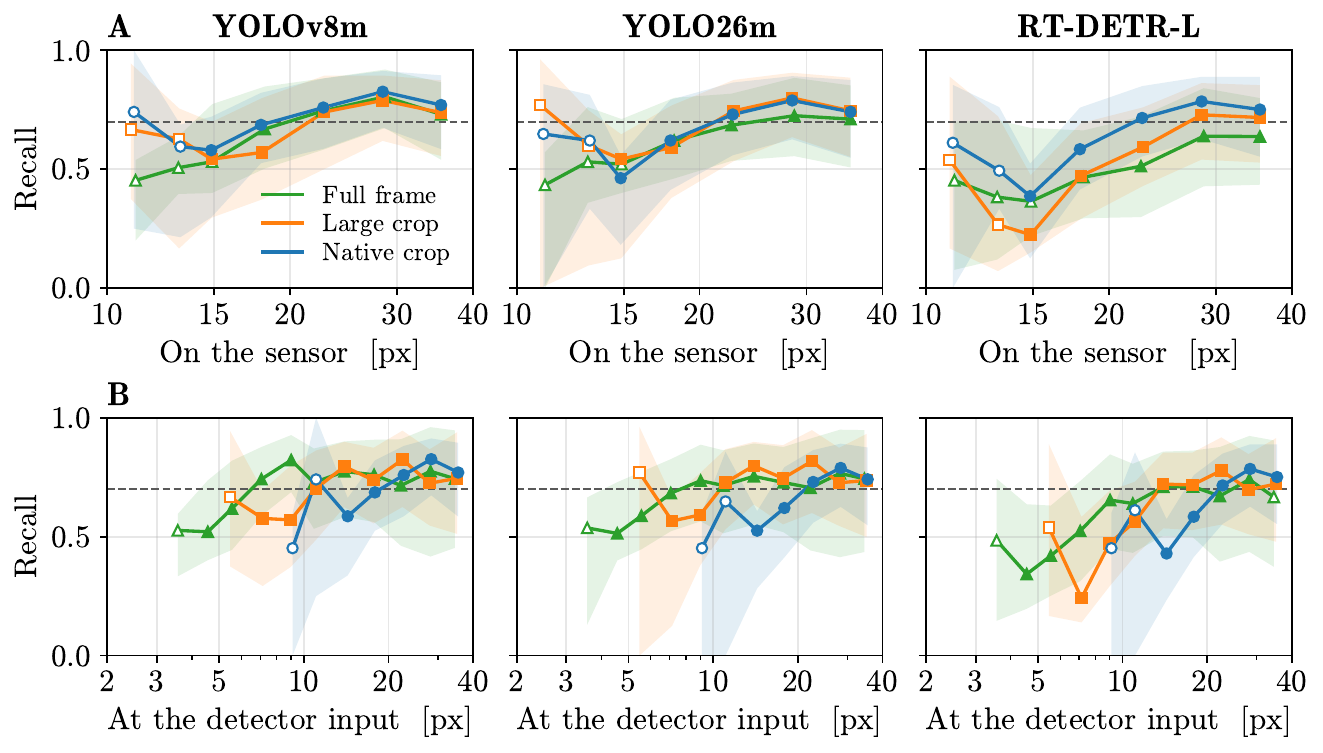}
	\caption{\textbf{Recall over the pixels on a person, counted on the sensor
			(A) and at the detector input (B), one column per detector and one
			line per pre-resize resolution.}
		Each cell is read at its operating threshold of three false alarms
		per full-frame area, $\text{IoU} \geq \num{0.1}$
		(\cref{sec:operating-point}). The size is the longest box edge,
		multiplied by $k$ in A, shown from \numrange{10}{40} sensor pixels in
		A and up to \num{40} input pixels in B. The bins are fixed and shared
		by the three lines, and a marker sits at the median size of its bin.
		Bands are \SI{95}{\percent} cluster bootstrap intervals over
		recording sequences. Open markers are bins with fewer than \num{100}
		boxes, and bins with fewer than \num{30} boxes are left out. The
		dashed line marks the recall of \num{0.7} at which the required size
		is read.}
	\label{fig:recall-vs-sensor-px}
\end{figure}

A person who spans $h$ pixels on the sensor reaches the detector with $h/k$
pixels, with $k = \num{3.2}$, \num{2} and \num{1}. If the detector input limited detection, the three pre-resize
resolutions would agree in input pixels, if the recording limited it, in
sensor pixels. \Cref{fig:recall-vs-sensor-px} reads
recall both ways for the three detectors with the highest ceilings, YOLOv8m,
YOLO26m and RT-DETR-L, each in a column of its own.

\begin{figure}[htbp]
	\centering
	\includegraphics[width=0.93\linewidth]{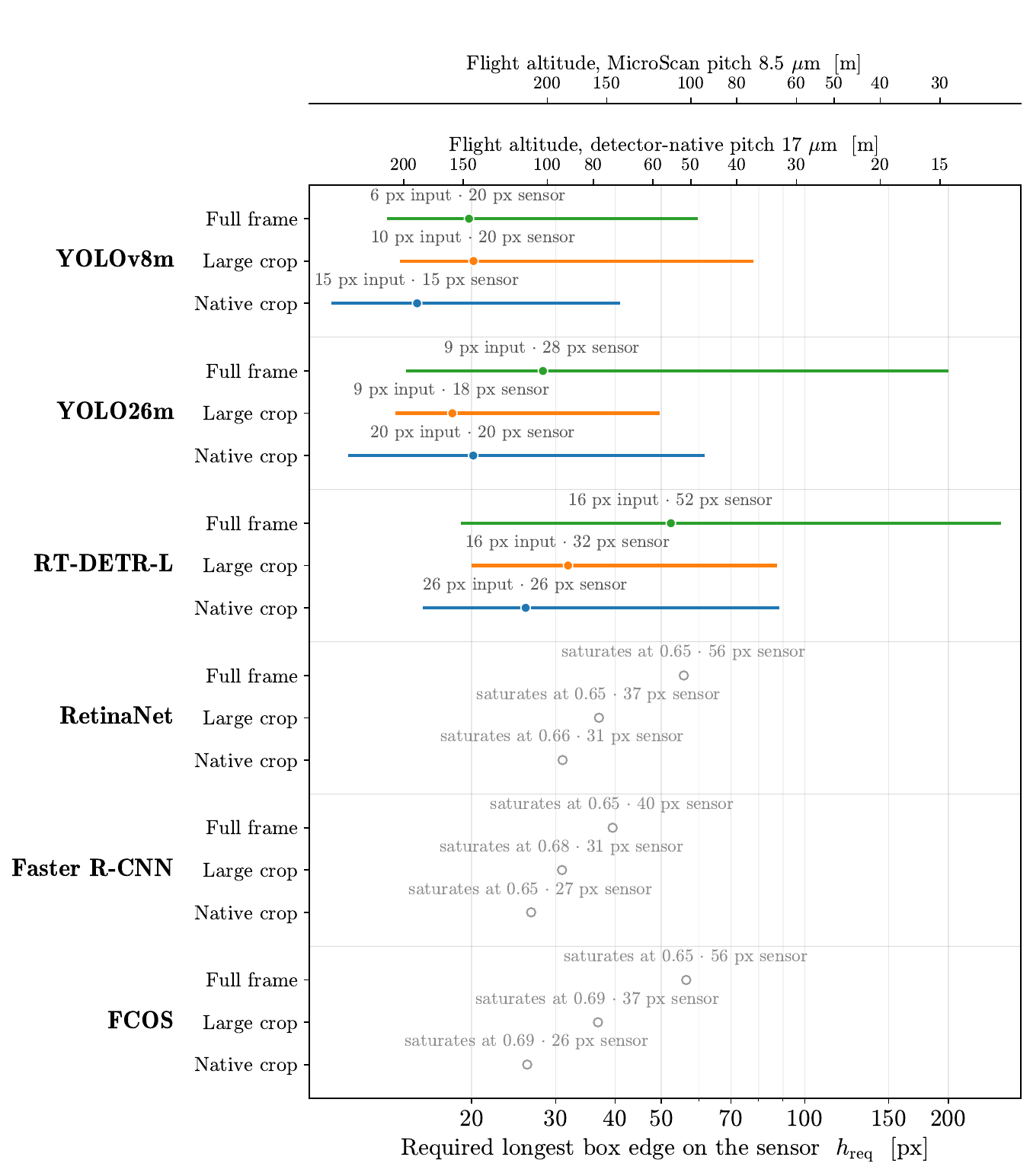}
	\caption{\textbf{Required longest box edge $h_{\mathrm{req}}$ in
		\emph{sensor} pixels at a recall of \num{0.7}, per model and
		pre-resize resolution, for all six detectors.} Three false
		alarms per full-frame area, $\text{IoU} \geq \num{0.1}$. The
		\textbf{dot} is the edge length at which the fitted recall curve of
		that cell reaches \num{0.7}. The \textbf{bar} is the \SI{95}{\percent} cluster
		bootstrap interval over recording sequences. A grey open
		\textbf{circle} marks a cell whose fitted curve saturates below
		\num{0.7}. It sits at the edge length at which that curve reaches
		\SI{95}{\percent} of its ceiling, and its label gives the ceiling.
		Each label gives the same length twice, in the
		${\sim}640$\,px input the detector sees and on the sensor after multiplying by $k$. The two upper axes convert that to the altitude of \cref{eq:altitude}
		for pixel pitches of \SI{17}{\micro\metre} and
		\SI{8.5}{\micro\metre}, assuming
		the viewing geometry of \cref{sec:altitude}.}
	\label{fig:p-req-forest-r80}
\end{figure}

Even large persons are found at most about three times in four. The fitted
ceilings of YOLOv8m, YOLO26m and RT-DETR-L lie between \num{0.73} and
\num{0.77} on every pre-resize resolution (\cref{tab:resize-cost}).

For YOLOv8m and YOLO26m the three pre-resize resolutions lie close together
when the pixels are counted on the sensor (\cref{fig:recall-vs-sensor-px}A).
Counted at the input, the same curves separate
(\cref{fig:recall-vs-sensor-px}B). At the same input size the native crop
finds fewer persons than the full frame, because on the native crop a small
input size also means a small person in the recording. More pixels at the
input therefore do not help a person whom the sensor recorded small. For
RT-DETR-L the native crop lies about \num{0.1} above the full frame on the
sensor from about \num{15} pixels upward, and at the input it still trails
the full frame, so RT-DETR-L lies between the two readings. All curves dip
near \num{15} sensor pixels. Below \num{16} sensor pixels the bins hold boxes
from only \numrange{12}{15} recording sequences, and three of them supply
\SIrange{72}{86}{\percent} of the boxes. A sequence in which most persons are
found dominates the bin at \numrange{10}{12} pixels, and one in which few are
found dominates the bins from \numrange{12}{16} pixels. The dip therefore
reflects which scenes the smallest persons come from rather than a drop of
recall with size. From about \num{25} sensor pixels the curves level off.
Within a
downscale factor of \num{3.2}, the recall of the YOLO detectors follows how
large a person is in the recording more closely than how many pixels the
detector receives.

\Cref{fig:p-req-forest-r80} condenses each curve to the size at which it
finds seven in ten persons. For YOLOv8m and YOLO26m that size lies between
\num{15} and \num{28} sensor pixels, for RT-DETR-L between \num{26} and
\num{52} (\cref{tab:requirement}). If the detector input set the requirement,
the native crop would need about three times fewer sensor pixels than the full
frame. YOLOv8m and YOLO26m need about a quarter fewer and RT-DETR-L half as
many. The values therefore lie between the two readings, closer to the sensor
pixels for the YOLO detectors. The intervals of single cells are wide and do
not separate the two readings. A comparison over all boxes at once does not
separate them clearly either (\cref{sec:app-robust}). One recall curve per
detector, fitted to the boxes of all three pre-resize resolutions, describes
YOLOv8m and YOLO26m better with the size in sensor pixels than in input pixels
in about four of five bootstrap replicates over recording sequences. For
RT-DETR-L the two sizes fit equally well (\cref{tab:scale-test}). Separate
curves per pre-resize resolution fit better still, so neither count explains
all of the difference between the resolutions.

\FloatBarrier
\subsection{Dependence on Detector, Training Scale, Matching Criterion and False-Alarm Budget}
\label{sec:rq2}

\begin{table}[htbp]
  \centering
  \small
  \setlength{\tabcolsep}{5pt}
  \caption{\textbf{Required longest box edge in sensor pixels at a recall of
           \num{0.7} under five operating definitions}, for YOLOv8m, YOLO26m and RT-DETR-L. The first three
           columns vary the matching criterion at three false alarms per
           full-frame area, which is \numlist{3;1.25;0.31} false alarms per
           image for the full frame, the large crop and the native crop. The
           first of them carries the \SI{95}{\percent} cluster bootstrap
           interval over recording sequences. The last two columns keep
           $\text{IoU} \geq \num{0.1}$ and vary the budget, to one
           false alarm per full-frame area and to three false alarms per image.
           A dash marks a cell whose ceiling lies on the lower bound of the
           fit or below \num{0.7}, or whose curve does not reach \num{0.7}
           within the observed sizes. Sensor pixels are pixels of the MicroScan grid. All values
           except the intervals are point estimates.}
  \label{tab:requirement}
  \tableinlined{%
    \begin{adjustbox}{max width=\linewidth}%
    \begin{tabular}{l l c c c c c}
    \toprule
    & & \multicolumn{3}{c}{3 FP per full-frame area, matched at} & \multicolumn{2}{c}{IoU 0.1, budget} \\
    \cmidrule(lr){3-5}\cmidrule(lr){6-7}
    Model & Pre-resize res. & IoU 0.1 & IoU 0.25 & IoU 0.5 & 1 per area & 3 FP/image \\
    \midrule
    YOLOv8m & Full frame & 20 (13--60) & 21 & {--} & 32 & 20 \\
     & Large crop & 20 (14--78) & 21 & 31 & 30 & 15 \\
     & Native crop & 15 (10--41) & 16 & 33 & 30 & {--} \\
    \midrule
    YOLO26m & Full frame & 28 (15--200) & 30 & {--} & 51 & 28 \\
     & Large crop & 18 (14--50) & 20 & 27 & 38 & {--} \\
     & Native crop & 20 (11--62) & 23 & {--} & {--} & {--} \\
    \midrule
    RT-DETR-L & Full frame & 52 (19--258) & 62 & {--} & 455 & 52 \\
     & Large crop & 32 (20--88) & 33 & {--} & 41 & 26 \\
     & Native crop & 26 (16--88) & 28 & {--} & {--} & 13 \\
    \bottomrule
\end{tabular}%
    \end{adjustbox}%
  }{%
    \fbox{\parbox[c][0.16\linewidth][c]{0.96\linewidth}{\centering
      \textbf{Table not built yet:}
      \texttt{tables/table\_requirement.tex}\\[0.4em]
      Run \texttt{src/scripts/make\_table\_requirement.py}, then
      \texttt{./script/fetch\_figure.sh out/table\_requirement.tex}}}%
  }
\end{table}

\begin{table}[htbp]
  \centering
  \small
  \setlength{\tabcolsep}{5pt}
  \caption{\textbf{Fitted ceiling and the box edge at which each detector
           reaches a recall of \num{0.7}, per model and pre-resize
           resolution, for YOLOv8m, YOLO26m and RT-DETR-L.} Three false
           alarms per full-frame area,
           $\text{IoU} \geq \num{0.1}$. The ceiling $c$ is that of the
           logistic fit of \cref{sec:operating-point}. The edge is given on
           the sensor and at the detector input. Values in parentheses are
           \SI{95}{\percent} cluster bootstrap intervals over recording
           sequences. Leading zeros of the ceiling are omitted.}
  \label{tab:resize-cost}
  \tableinlined{%
    \begin{adjustbox}{max width=\linewidth}%
    \begin{tabular}{l l c c c}
    \toprule
    & & & \multicolumn{2}{c}{Longest box edge at recall 0.7 [px]} \\
    \cmidrule(lr){4-5}
    Model & Pre-resize res. & Ceiling $c$ & on the sensor & at the input \\
    \midrule
    YOLOv8m & Full frame & .76 (.66--1.00) & 20 (13--60) & 6 \\
     & Large crop & .77 (.67--1.00) & 20 (14--78) & 10 \\
     & Native crop & .75 (.66--.92) & 15 (10--41) & 15 \\
    \midrule
    YOLO26m & Full frame & .75 (.64--1.00) & 28 (15--200) & 9 \\
     & Large crop & .76 (.66--.95) & 18 (14--50) & 9 \\
     & Native crop & .73 (.62--.90) & 20 (11--62) & 20 \\
    \midrule
    RT-DETR-L & Full frame & .74 (.58--1.00) & 52 (19--258) & 16 \\
     & Large crop & .76 (.62--.97) & 32 (20--88) & 16 \\
     & Native crop & .74 (.61--.91) & 26 (16--88) & 26 \\
    \bottomrule
\end{tabular}%
    \end{adjustbox}%
  }{%
    \fbox{\parbox[c][0.16\linewidth][c]{0.96\linewidth}{\centering
      \textbf{Table not built yet:}
      \texttt{tables/table\_resize\_cost.tex}\\[0.4em]
      Run \texttt{src/scripts/make\_table\_requirement.py}, then
      \texttt{./script/fetch\_figure.sh out/table\_resize\_cost.tex}}}%
  }
\end{table}

A stricter matching criterion raises the requirement (\cref{tab:requirement}).
At $\text{IoU} \geq \num{0.25}$ it grows by up to a fifth. At
$\text{IoU} \geq \num{0.5}$ only three of the nine cells still reach a recall
of \num{0.7}, because the stricter criterion lowers the ceilings to or below
the target.
The false-alarm budget matters as much. Counted per image instead of per
ground area, three false alarms let the native crop lower its threshold much
further, because a native crop covers a tenth of the ground of a full frame.
The recall of RT-DETR-L on the native crop then reaches \num{0.7} at half the
sensor pixels, and the curves of YOLOv8m and YOLO26m flatten so far that no
requirement can be read (last column of \cref{tab:requirement}). The
comparison of single curves reverses and favours the input pixels, clearly
for RT-DETR-L (\cref{tab:scale-test}). Whether recall follows the sensor or
the input pixels therefore depends on how the false alarms are counted. The
size of the budget matters too. At one false alarm per full-frame area
YOLOv8m needs about half again as many sensor pixels on the full frame and
the large crop and YOLO26m about twice as many, and three of the nine cells
no longer reach \num{0.7} at a plausible size.

RetinaNet, Faster R-CNN and FCOS saturate at \numrange{0.65}{0.69}, below the
target, and have no requirement at a recall of \num{0.7}
(\cref{fig:p-req-forest-r80}). Among the three best detectors the choice matters
at least as much as the image scale a detector was trained on. At a matched
scale RT-DETR-L needs \numrange{1.7}{2.6} times as many sensor pixels as
YOLOv8m. Applied to the test split of another pre-resize resolution, a
detector needs up to \SI{60}{\percent} more sensor pixels in most cases, and
between the full frame and the native crop it no longer reaches \num{0.7} at
all (\cref{sec:app-cross}).

\FloatBarrier
\subsection{Projected Flight Altitude and Coverage Width}
\label{sec:rq3}
\begin{figure}[htbp]
  \centering
  \includegraphics[width=\linewidth]{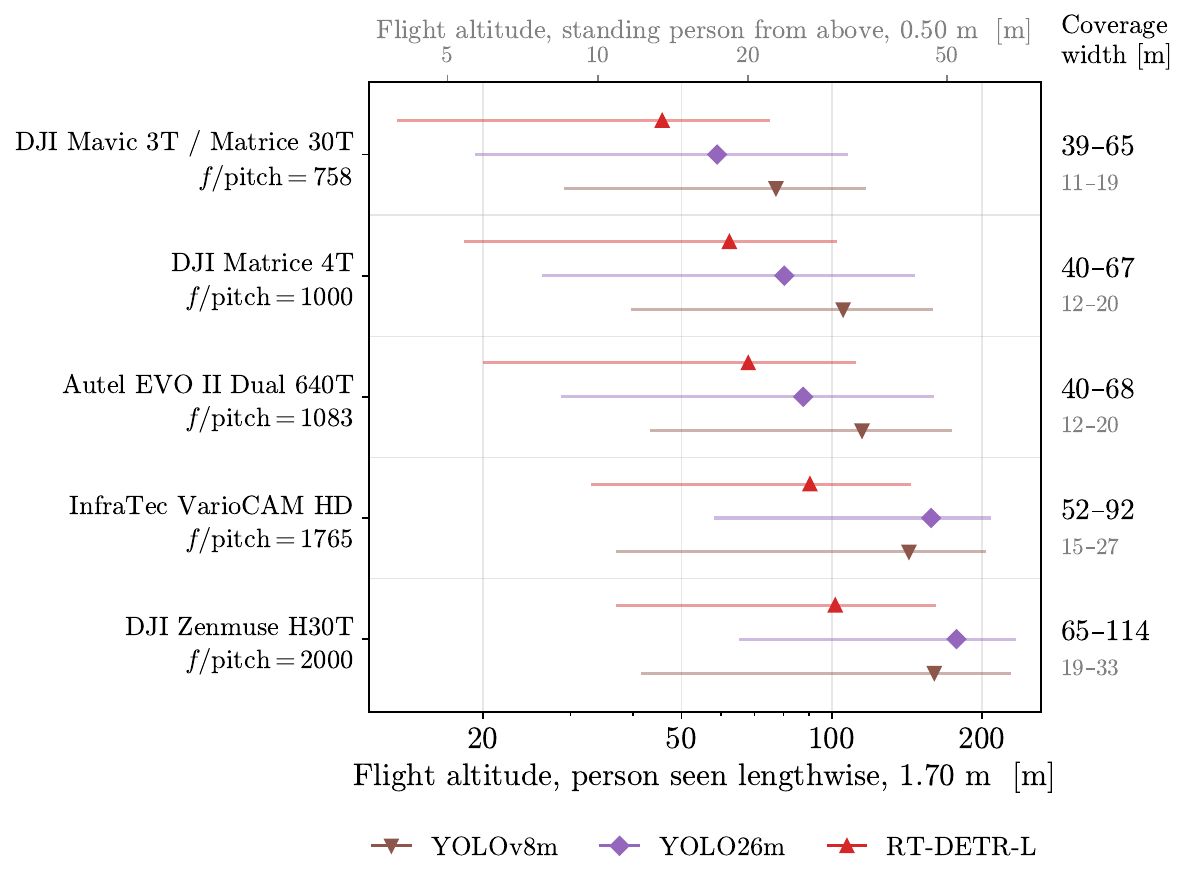}
  \caption{\textbf{Projected flight altitude and coverage width at that
           altitude for five thermal cameras}, for YOLOv8m, YOLO26m and
           RT-DETR-L at a recall of \num{0.7}, three false alarms per
           full-frame area and $\text{IoU} \geq \num{0.1}$. The marker is the altitude of \cref{eq:altitude} at the
           pre-resize resolution whose downscale factor matches the camera, at
           the edge of the frame. The lower axis reads it for a person seen
           lengthwise at \SI{1.70}{\metre}, the grey upper axis for a standing
           person seen from directly above with a shoulder width of
           \SI{0.50}{\metre}. The bar is the \SI{95}{\percent} cluster
           bootstrap interval of the requirement over recording sequences. The
           right column gives the coverage width of \cref{eq:coverage} at that
           altitude as the range over the three detectors, in black for the
           person seen lengthwise and in grey for the standing person.
           Cameras are ordered by $f/\text{pitch}$, printed below each name.
           The VarioCAM HD is the recording camera, read at the pitch of its
           detector elements.}
  \label{fig:camera-planning}
\end{figure}

With $h_{\mathrm{req}}$ between \num{15} and \num{32} sensor pixels on the
crops that match current payloads, \cref{eq:coverage} gives a ground sampling
distance of at most about \SIrange{5}{10}{\centi\metre} for a person seen
lengthwise. \Cref{fig:camera-planning} carries the requirement to five
cameras, each read against the pre-resize resolution whose downscale factor
matches its format, and \cref{tab:cameras} in \cref{sec:app-cameras} lists the
values. Across the three detectors, the Mavic 3T and the Matrice 30T project
to \SIrange{46}{77}{\metre} and the Zenmuse H30T to
\SIrange{102}{178}{\metre}. The intervals of the requirement widen both
ranges considerably. For a standing person seen from directly above the
altitudes drop by a factor of \num{3.4}. The H30T reaches its altitude through
its focal length, and its pixel count gives it about \num{1.7} times the
coverage width of the \num{640}$\times$\num{512} payloads. That gain rests on
the result that a resize by a factor of two does not raise the requirement in
sensor pixels. At these altitudes a detector finds seven in ten persons of the
size it is planned for. Even a person who appears much larger is still missed
about one time in four.

The projection follows the definition of the requirement
(\cref{tab:requirement}). The criterion of $\text{IoU} \geq \num{0.25}$
lowers the altitudes by up to a sixth, and at $\text{IoU} \geq \num{0.5}$
most cells have no requirement. At one false alarm per full-frame area only
YOLOv8m keeps a requirement on the native crop, and the Mavic 3T projects to
about \SI{40}{\metre}. The altitude a team may fly therefore depends on how
false alarms are counted and how many are accepted at least as much as on
what counts as a detection or on which of the three detectors runs on
board.

\section{Discussion}
\label{sec:discussion}

The ceiling is the first limit a search meets. On recording sequences the
detectors have not seen, YOLOv8m, YOLO26m and RT-DETR-L find at most about
three in four persons, however large they appear. On an earlier split that
assigned single frames, the same detectors found about nine in ten
(\cref{sec:app-split}). Nearly all test boxes of that split had a frame
recorded \SI{10}{\second} earlier or later in the training split, and the
detectors were in effect tested on scenes they had been trained on. On that
split they also found seven in ten persons at fewer sensor pixels. Leakage
between neighbouring frames therefore inflates how many persons a detector
finds and makes the size it needs appear smaller. The contrast stems from one dataset, but other
aerial datasets built from continuous recordings share its structure. Where
such a dataset is split by single frames, its recall likely overstates what a
detector achieves in a new search area, and a split by recording sequence
avoids the bias.

The missed large persons concentrate in a few scenes (\cref{sec:app-misses}).
A fifth of the recording sequences carries more than four in five of the
misses, while other sequences are nearly solved. YOLOv8m and YOLO26m produce
no prediction at all for about one large person in five, whereas RT-DETR-L
marks nearly all of them but leaves more than one in five below its
threshold. Persons lying across the frame are found more often than upright
ones, and persons cut by the frame border slightly less often than the
average. The ceiling therefore reflects scenes the
detectors do not transfer to more than the size of the persons, and more
recording sequences in training are the likeliest remedy.

The three pre-resize resolutions come close once the pixels are counted on the
sensor and the false alarms per ground area, and the closeness has a direct
interpretation. All three show the same persons, and whatever makes a small
person hard to detect in the recording is carried into every variant. Such
causes are a lower thermal contrast with distance, the blur of the optics and
of the MicroScan, and a less certain annotation. Under this reading, the
decline of recall below about \num{25} sensor pixels is determined by the
recording as much as by the detectors. The agreement is not complete. The
native crop needs a quarter fewer sensor pixels than the full frame with the
YOLO detectors and half as many with RT-DETR-L, whose curve on the full frame
rises slowly.
A second reading concerns the training scale. Each pre-resize resolution has
its own detectors, trained on its own distribution of object sizes, and a
detector trained at one scale is known to lose accuracy at
another~\citep{singh2018snip}. The test boxes of the three variants are
distributed alike in sensor pixels, and about one in eight lies below
\num{20} sensor pixels. A detector that fails on the smallest part of the
persons it was trained on would produce a similar agreement. Evaluating each
detector on the other pre-resize resolutions measures the training scale
directly (\cref{sec:app-cross}). On another resolution the detectors mostly
need up to \SI{60}{\percent} more sensor pixels, and between the full frame
and the native crop none of them reaches a recall of \num{0.7}. The scale a
detector is trained on therefore has an effect of its own, and a detector
should be trained at the scale at which it will be applied. Among
detectors trained at the scale they are tested on, the requirement agrees
across the pre-resize resolutions within its intervals, as the reading in
recorded detail predicts. The cross evaluation cannot remove the second
reading entirely. Each test split shares its distribution of sizes with the
training split of the same resolution, so the smallest persons a detector is
tested on are also the smallest it was trained on.

The requirement lies where \citet{dollar2012pedestrian} drew the boundary of
their far scale. Pedestrians under \num{30} pixels tall were missed almost
entirely by the detectors of that benchmark. The comparison spans a decade,
a different spectrum and a ground-level view. The loss of accuracy that
\citet{shermeyerEffectsSuperResolutionObject2019} and
\citet{clarkInvestigatingResolutionPerformanceTradeoff2023} report over
coarser simulated levels is consistent with a requirement in recorded detail.
The criteria of \citet{johnson1958analysis} and the TTP
metric~\citep{vollmerhausen2003ttp} fix a number of pixels for a human
observer. For a detector that number depends on the operating definition,
above all on how the false alarms are counted (\cref{tab:requirement}), so it
has to be measured together with that definition.
For a search the criterion of $\text{IoU} \geq \num{0.5}$ is stricter than the
task requires, which needs the person found and not the box
placed~\citep{pyrro2021rethinking}. For a small box a displacement of one or
two pixels counts as a missed person and a false alarm at once. The loose
criterion of $\text{IoU} \geq \num{0.1}$ is therefore the reported one. It
applies alike to every size and pre-resize resolution. A criterion relaxed
only for small boxes would draw its boundary in input pixels and judge the
same person loosely on the full frame and strictly on the native crop, and
the boundary would fall into the size range in which the requirement is
measured. The loose criterion has a price. The requirement says nothing about
how well a box is placed, and it is not comparable with values at the COCO
criterion of $\text{IoU} \geq \num{0.5}$, at which only three of the nine
cells reach a recall of \num{0.7} (\cref{tab:requirement}).

YOLOv8m, YOLO26m and RT-DETR-L saturate higher than the torchvision
detectors. That gap compares detector and recipe together
(\cref{tab:training}). Mosaic augmentation does not explain the gap, because
RT-DETR-L is trained without it, but separating detector from recipe would
need one recipe across families. All detectors
were trained from random weights. Detectors in operational use are usually
initialised from COCO, and their requirement can differ from the measured one
in either direction.

\subsection{Limitations}
\label{sec:limitations}
The test splits hold \num{72} recording sequences per pre-resize resolution,
pooled over the seeds, and the intervals of a single cell often span a factor
of four and for two cells more than ten. The projected altitudes are those at
which a detector finds seven in ten persons. A recall of \num{0.7} is a
choice, close to the ceilings of all reported cells, where the curves
flatten. Between recalls of \num{0.6} and \num{0.7} the requirement grows from
\numrange{12}{28} to \numrange{15}{52} sensor pixels, and the ratio of the
native crop to the full frame falls for YOLO26m and RT-DETR-L
(\cref{tab:target-sensitivity}). For RT-DETR-L on the full frame it nearly
doubles between the two targets. The budget of three false alarms per
full-frame area assumes that an operator reviews a search area rather than a
number of frames, and the requirement depends on that budget more strongly
than on the matching criterion (\cref{sec:app-fp-sensitivity}).
The variants emulate one component of altitude. A crop changes how much ground
an input pixel covers but not the atmospheric attenuation, thermal contrast,
motion blur or viewing angle of a higher flight. Downscaling is not a coarser
sensor either. The resize averages part of the noise away, whereas a camera
that records the coarser ground sampling distance natively has its own noise,
modulation transfer and aliasing. The data come from one camera and one
dataset, recorded from cable cars, masts, towers and bridges, and show people
obliquely, whereas a UAV search often looks down more steeply. Without
retraining, the detectors need about as many sensor pixels on the AIResQ
Benchmark as on the native crop and mostly more on other datasets
(\cref{sec:app-external}).
Three seeds per configuration allow a descriptive comparison and no tests of
significance. The seed sets the split and the initialisation together, so the
seed spread mixes data and training variance, and the bootstrap intervals do
not contain the training variance. The share of persons clipped by the frame
border grows as the crop window shrinks, and its effect on training is not
controlled.

\section{Conclusion}
\label{sec:conclusion}
Cropping and resizing windows of one set of thermal captures separates the
pixels a sensor records on a person from the pixels that reach the detector.
On recording sequences the detectors have not seen, the best of them find at
most \SIrange{73}{77}{\percent} of even large persons, about \num{0.2} fewer
than a split of single frames suggests. With the false alarms counted per
ground area, recall follows the pixels on the sensor more closely than the
pixels at the detector input, clearly for the YOLO detectors and only partly
for RT-DETR-L. Counting a person as found when a prediction overlaps it at
$\text{IoU} \geq \num{0.1}$, the best-performing detectors find seven in ten
persons at \numrange{15}{52} sensor pixels, with intervals that reach from
about \num{10} to \num{90} and for two cells to more than \num{200}. A
detector trained at another image scale than the one it is applied to mostly
needs up to \SI{60}{\percent} more sensor pixels, and counting the false
alarms per image instead of per ground area makes the resize appear to cost
recall. Projected through the optics of current payloads, the requirement
corresponds to about \SIrange{5}{10}{\centi\metre} of ground per pixel, to
\SIrange{46}{77}{\metre} for the Mavic 3T and to \SIrange{102}{178}{\metre}
for the Zenmuse H30T, whose \num{1280}$\times$\num{1024} pixels cover about
\num{1.7} times the width. The interval of the requirement widens the first
projection to \SIrange{13}{117}{\metre}, a person seen from directly above
lowers the altitudes by a factor of \num{3.4}, and the projections assume an
image quality comparable to that of the recording camera.
Three steps would test what is so far only computed. Downscale factors beyond
\num{3.2} would locate the size at which the detector input takes over from
the recording. Recording the same scenes with a \num{640}$\times$\num{512} and
a \num{1280}$\times$\num{1024} camera would test whether the requirement
transfers between cameras as the optics predict. Flights at graded
altitudes~\citep{dumencicExperimentalValidationUAV2025} would show how far
atmosphere, contrast and viewing angle lower the projected altitudes.

\pagebreak

\section*{CRediT authorship contribution statement}
\textbf{Johannes B\"uttner:} Conceptualization, Methodology, Software,
Formal analysis, Investigation, Data curation, Visualization,
Writing -- original draft.
\textbf{Bernd R. Pinzer:} Supervision, Funding acquisition,
Writing -- review \& editing.

\section*{Declaration of competing interest}
The authors declare that they have no known competing financial interests or
personal relationships that could have appeared to influence the work
reported in this paper.

\section*{Funding}
This work was financially funded by the Federal Ministry of Research,
Technology and Space (BMFTR) in Germany (grant number: 13N16624) and by the
Bavarian State Ministry of Science and the Arts within the Hightech Agenda
Bavaria.

\section*{Data availability}
The thermal frames and annotations come from the AIResQ
dataset~\citep{buttnerHighresolutionThermalInfrared2026}. The external check
uses the AIResQ Benchmark, which is openly available on
Zenodo~\citep{buttner2025airesqbenchmark}, and six public thermal UAV datasets
cited in the text. The derived crops and the code are available from the
corresponding author on request.

\section*{Declaration of generative AI and AI-assisted technologies in the
manuscript preparation process}
During the preparation of this work the authors used Claude (Anthropic) in
order to translate German drafts into English, edit the language, and write
analysis and plotting code. After using this tool, the authors reviewed and
edited the content as needed and take full responsibility for the content of
the published article.

\section*{Acknowledgements}
The authors thank the Bergwacht Allg\"au for their support during the
recordings, and the Tegelbergbahn and the Oberstdorf Kleinwalsertal
Bergbahnen for access to their cable cars.

\appendix

\section{Detection Accuracy per Run}
\label{sec:app-accuracy}

\begin{figure}[htbp]
	\centering
	\includegraphics[width=\linewidth]{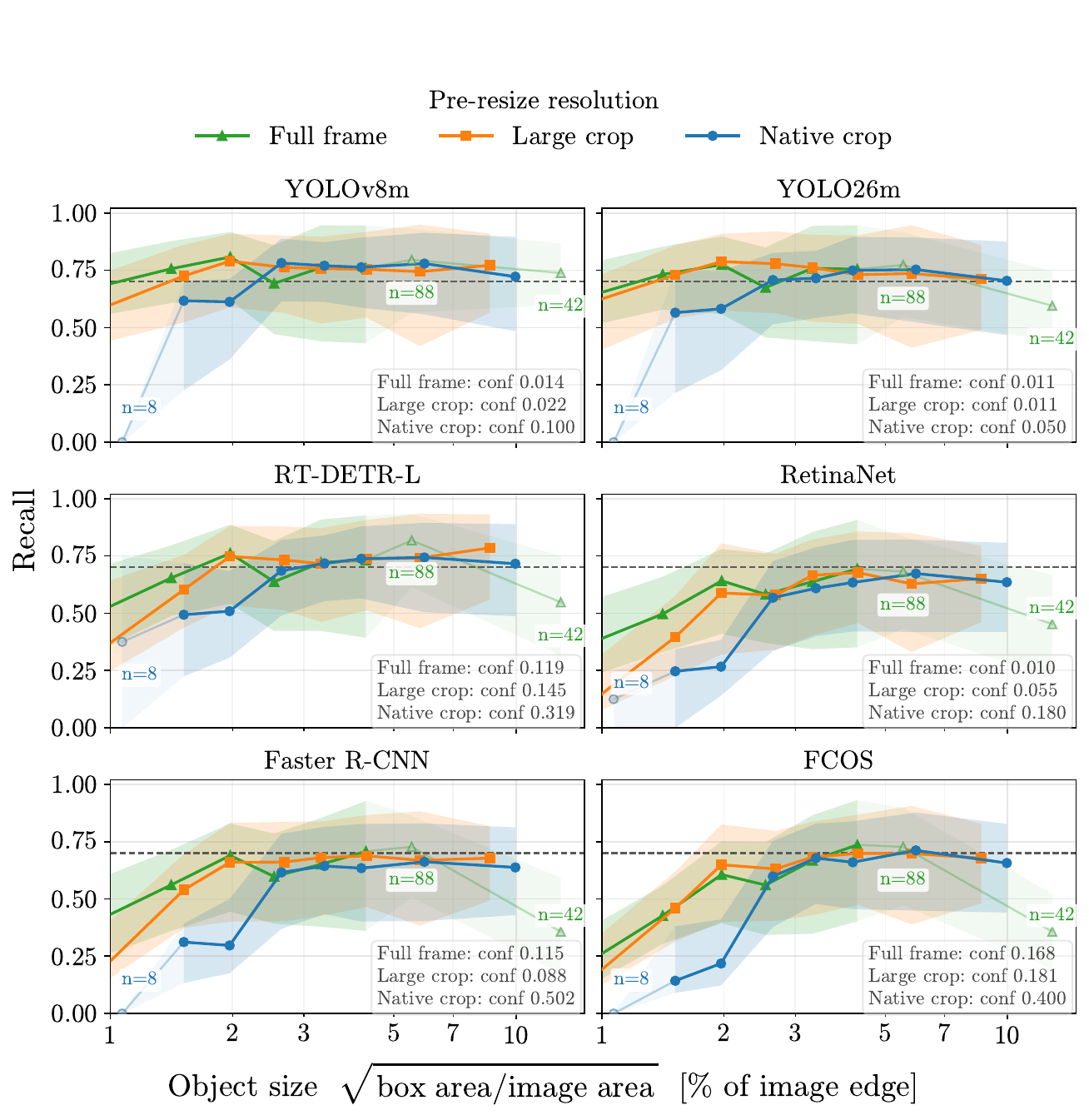}
	\caption{\textbf{Recall versus relative object size, one panel per model, one line per
			pre-resize resolution, the full frame
			first in the legend and the crops derived from it after it.} Recall
		at the operating point of \cref{sec:operating-point}, three false
		alarms per full-frame area and $\text{IoU} \geq \num{0.1}$, with the
		threshold set per cell. The
		\texttt{conf} values in each panel are those thresholds. The bins are eight
		quantile bins of all ground-truth sizes and are shared by every
		panel. Bands are \SI{95}{\percent} cluster bootstrap intervals over
		recording sequences. Bins holding fewer than
		\num{100} boxes are drawn faded with grey markers and carry their box
		count in the colour of their pre-resize resolution.}
	\label{fig:recall-vs-size}
\end{figure}

\Cref{tab:main} reports aggregate accuracy per detector and pre-resize
resolution. mAP$_{50}$ and mAP$_{50:95}$ are computed with torchmetrics using
its pycocotools backend, and the size-stratified metrics directly with
COCOeval. Objects are stratified by area following COCO~\citep{lin2014coco},
with two deviations. COCO's small stratum ($<32^2$ input pixels) holds \SI{97}{\percent},
\SI{88}{\percent} and \SI{52}{\percent} of the test boxes at
the full frame, the large crop and
the native crop and is subdivided at $20^2$ into a tiny stratum and
a $20\text{--}32$ stratum. COCO's large stratum ($>96^2$) holds on average
\num{5.0}, \num{6.0} and \num{30.3} boxes per test split, averaged over the
three seeds, and is omitted. Every variant is
scored on its own test split with its own distribution of object sizes, so
these aggregates vary with recorded detail and object size at once and do not
separate the two. Within one pre-resize resolution they compare the detectors
on the same test split. YOLOv8m and YOLO26m lie close together with RT-DETR-L
slightly below, and the three torchvision detectors trail the best detector by
\numrange{0.15}{0.27} in \mbox{mAP$_{50}$}. The standard deviations over the
seeds are large, up to \num{0.15} in mAP$_{50}$, because each seed tests on
different recording sequences. \Cref{fig:recall-vs-size} shows the recall of
each detector over the relative object size.

\begin{table}[htbp]
  \centering
  \small
  \setlength{\tabcolsep}{4pt}
  \caption{\textbf{Detection accuracy after training from scratch, per model and
           pre-resize resolution (\num{54} runs).} Mean over seeds
           \{40,41,42\} with the sample standard deviation as a subscript. Leading zeros are
           omitted, and $^{\dagger}$ would mark a cell backed by a single seed.
           Size strata are tiny ($<\!20^2$), $20\text{--}32$ and medium
           ($32^2$--$96^2$) px, and COCO's large bucket is omitted.
           \textbf{Bold} marks the best value per column \emph{within each
           pre-resize resolution}, not across the table. All detectors on
           the native crop are trained with a \SI{50}{\percent} training
           background share. Metrics use the \emph{unbalanced} image set,
           whose empty-frame share differs across variants (over the three
           seeds \SI{43.9}{\percent}/\SI{54.9}{\percent}/%
           \SI{85.4}{\percent}).}
  \label{tab:main}
  \begin{adjustbox}{max width=\linewidth}
  \begin{tabular}{l l cccccc}
    \toprule
    Model & Pre-resize res. & {mAP$_{50}$} & {mAP$_{50:95}$} & {AP$_{\text{tiny}}$} & {AP$_{20\text{--}32}$} & {AP$_{M}$} & {AR$_{100}$} \\
    \midrule
    YOLOv8m       & Full frame         & $.559_{\pm .092}$ & $.302_{\pm .057}$ & $.290_{\pm .065}$ & $.454_{\pm .051}$ & $\mathbf{.340}_{\pm .078}$ & $.392_{\pm .060}$ \\
                  & Large crop         & $.632_{\pm .125}$ & $.367_{\pm .078}$ & $.314_{\pm .118}$ & $\mathbf{.460}_{\pm .142}$ & $\mathbf{.543}_{\pm .110}$ & $.453_{\pm .088}$ \\
                  & Native crop        & $\mathbf{.638}_{\pm .135}$ & $.375_{\pm .093}$ & $\mathbf{.263}_{\pm .064}$ & $\mathbf{.356}_{\pm .220}$ & $.435_{\pm .077}$ & $.495_{\pm .103}$ \\
    \midrule
    YOLO26m       & Full frame         & $\mathbf{.563}_{\pm .084}$ & $\mathbf{.323}_{\pm .051}$ & $\mathbf{.312}_{\pm .056}$ & $\mathbf{.490}_{\pm .141}$ & $.336_{\pm .046}$ & $\mathbf{.419}_{\pm .061}$ \\
                  & Large crop         & $\mathbf{.644}_{\pm .130}$ & $\mathbf{.372}_{\pm .079}$ & $\mathbf{.328}_{\pm .120}$ & $.444_{\pm .134}$ & $.519_{\pm .074}$ & $.468_{\pm .095}$ \\
                  & Native crop        & $\mathbf{.638}_{\pm .136}$ & $\mathbf{.377}_{\pm .094}$ & $.258_{\pm .055}$ & $.351_{\pm .212}$ & $\mathbf{.454}_{\pm .122}$ & $.490_{\pm .099}$ \\
    \midrule
    RT-DETR-L     & Full frame         & $.491_{\pm .071}$ & $.268_{\pm .034}$ & $.258_{\pm .035}$ & $.446_{\pm .161}$ & $.280_{\pm .061}$ & $.407_{\pm .053}$ \\
                  & Large crop         & $.574_{\pm .114}$ & $.332_{\pm .066}$ & $.282_{\pm .119}$ & $.423_{\pm .123}$ & $.492_{\pm .100}$ & $\mathbf{.494}_{\pm .080}$ \\
                  & Native crop        & $.590_{\pm .145}$ & $.348_{\pm .102}$ & $.228_{\pm .063}$ & $.330_{\pm .225}$ & $.423_{\pm .100}$ & $\mathbf{.552}_{\pm .096}$ \\
    \midrule
    RetinaNet     & Full frame         & $.306_{\pm .059}$ & $.134_{\pm .024}$ & $.125_{\pm .031}$ & $.246_{\pm .124}$ & $.154_{\pm .059}$ & $.239_{\pm .026}$ \\
                  & Large crop         & $.408_{\pm .083}$ & $.196_{\pm .031}$ & $.136_{\pm .066}$ & $.314_{\pm .087}$ & $.353_{\pm .092}$ & $.328_{\pm .051}$ \\
                  & Native crop        & $.484_{\pm .122}$ & $.269_{\pm .073}$ & $.118_{\pm .053}$ & $.249_{\pm .187}$ & $.364_{\pm .082}$ & $.443_{\pm .084}$ \\
    \midrule
    Faster R-CNN  & Full frame         & $.374_{\pm .035}$ & $.173_{\pm .002}$ & $.165_{\pm .011}$ & $.256_{\pm .140}$ & $.149_{\pm .058}$ & $.268_{\pm .040}$ \\
                  & Large crop         & $.485_{\pm .111}$ & $.243_{\pm .046}$ & $.198_{\pm .081}$ & $.339_{\pm .114}$ & $.339_{\pm .150}$ & $.337_{\pm .081}$ \\
                  & Native crop        & $.468_{\pm .130}$ & $.252_{\pm .082}$ & $.149_{\pm .033}$ & $.231_{\pm .191}$ & $.319_{\pm .053}$ & $.395_{\pm .100}$ \\
    \midrule
    FCOS          & Full frame         & $.289_{\pm .010}$ & $.126_{\pm .007}$ & $.115_{\pm .006}$ & $.287_{\pm .170}$ & $.186_{\pm .031}$ & $.222_{\pm .025}$ \\
                  & Large crop         & $.440_{\pm .090}$ & $.216_{\pm .036}$ & $.152_{\pm .067}$ & $.340_{\pm .118}$ & $.400_{\pm .155}$ & $.332_{\pm .053}$ \\
                  & Native crop        & $.471_{\pm .121}$ & $.242_{\pm .053}$ & $.115_{\pm .050}$ & $.218_{\pm .150}$ & $.339_{\pm .099}$ & $.413_{\pm .068}$ \\
    \bottomrule
\end{tabular}
  \end{adjustbox}
\end{table}

\FloatBarrier

\section{Background Share in Training}
\label{sec:app-background}

\begin{figure}[htbp]
  \centering
  \includegraphics[width=\linewidth]{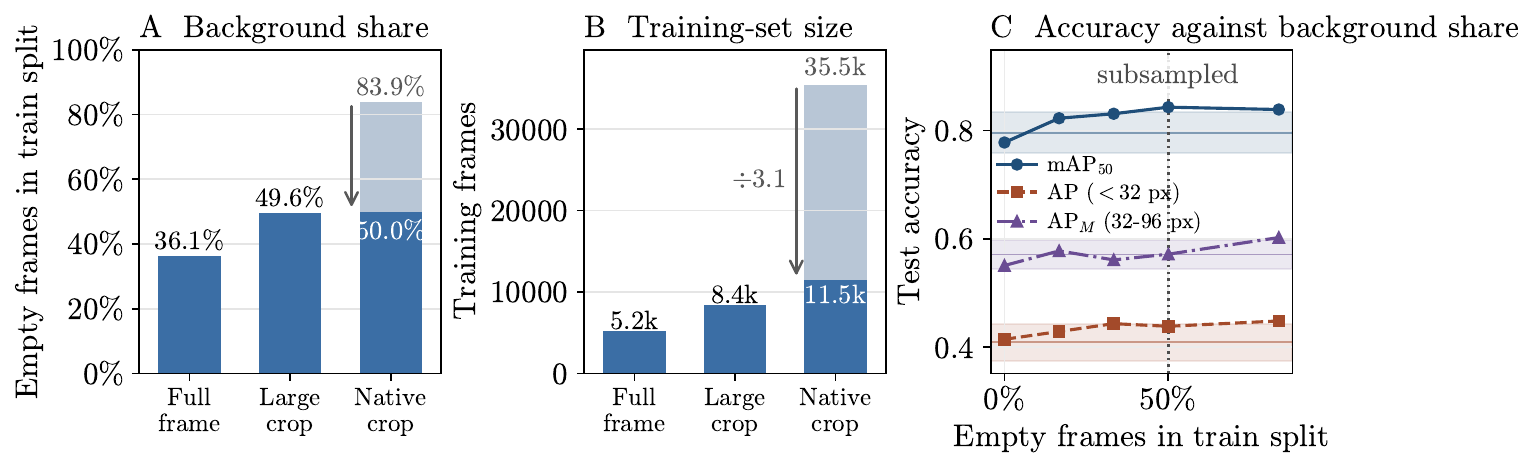}
  \caption{\textbf{Training splits of the three pre-resize resolutions and
           the effect of the background share, on the earlier split by single
           frames, seed~\num{40}.} \textbf{A}~empty-frame share in the
           training split. \textbf{B}~training-set size in thousands of
           frames. For the native crop the pale bar is the original split, the
           solid bar the split subsampled to an empty share of
           \SI{50}{\percent}, and the arrow marks the subsampling.
           \textbf{C}~test accuracy of YOLOv8m on the native crop against the
           empty share of its training split, on an identical test set, a
           single series and not a mean. Besides mAP$_{50}$ the panel shows AP
           below \SI{32}{px} (COCO's small bucket, the tiny and
           \num{20}--\num{32} strata pooled, \num{412} boxes) and AP$_{M}$
           over \SIrange{32}{96}{px} (\num{511} boxes). The dotted line marks
           the subsampling to \SI{50}{\percent}. Shaded bands are one standard
           deviation over the three seeds of the original split.}
  \label{fig:train-composition}
\end{figure}

The native crop holds far more empty frames than the other two pre-resize
resolutions, and its training split is subsampled to an empty share of
\SI{50}{\percent} (\cref{sec:models}). This appendix shows what the
subsampling changes. The experiment was run once, for YOLOv8m at
seed~\num{40} on the earlier split that assigned single frames
(\cref{sec:app-split}), and was not repeated on the split by recording
sequence.

\Cref{fig:train-composition}A and~B show the training splits. The full frame
holds \SI{36.1}{\percent} empty frames and the large crop
\SI{49.6}{\percent}. The native crop holds \SI{83.9}{\percent}, and the
subsampling to \SI{50.0}{\percent} shrinks its training split from
\num{35491} to \num{11457} frames, by a factor of \num{3.1}. Validation and
test splits keep all their frames.

The subsampling barely moves aggregate accuracy
(\cref{fig:train-composition}C, \cref{tab:background-effect}). Each change
stays within about one standard deviation over the seeds of the original
split. It does move recall at a fixed false-alarm budget. Matched at
$\text{IoU} \geq \num{0.5}$ and at one false alarm per image, the recall on
boxes below $20^2$ input pixels rises from \num{0.70} to \num{0.78}. At
\num{0.1} false alarms per image the overall recall rises from \num{0.77} to
\num{0.83}. Removing the empty frames altogether is a different step and
lowers all three accuracy measures. All differences come from one detector and
one seed. They locate the effect at that setting without measuring it in
general.

\begin{table}[htbp]
  \centering
  \small
  \caption{\textbf{Change in test accuracy of YOLOv8m on the native crop
           when the empty frames of its training split are reduced}, against
           training on the original split with \SI{83.9}{\percent} empty
           frames. Earlier split by single frames, seed~\num{40}, identical
           test set. The last row is the sample standard deviation over the
           three seeds of the original split.}
  \label{tab:background-effect}
  \begin{tabular}{l c c c}
    \toprule
    Training split & mAP$_{50}$ & AP $<$ \SI{32}{px} & AP$_{M}$ \\
    \midrule
    Subsampled to \SI{50}{\percent} empty & $+\num{0.004}$ & $-\num{0.010}$ & $-\num{0.031}$ \\
    No empty frames & $-\num{0.061}$ & $-\num{0.034}$ & $-\num{0.052}$ \\
    \midrule
    Standard deviation over seeds & \num{0.038} & \num{0.034} & \num{0.027} \\
    \bottomrule
  \end{tabular}
\end{table}

\FloatBarrier

\section{What the False-Alarm Budget Decides}
\label{sec:app-fp-sensitivity}

\Cref{tab:fp-sensitivity} repeats the required size at four budgets,
\numlist{1;2;3;5} false alarms per full-frame area. A tighter budget
raises the threshold, lowers the whole recall curve and pushes the ceilings
towards the target of \num{0.7}. At one false alarm per full-frame area two
native-crop cells no longer reach the target, and RT-DETR-L on the full frame
reaches it only at an implausible size. At five false alarms per full-frame
area the curve of YOLOv8m on the native crop flattens so far that no
requirement can be read. The torchvision detectors reach the target in three
cells, and only at five false alarms. Over YOLOv8m and YOLO26m on the full
frame and the large crop the required size spans \numrange{30}{51} sensor
pixels at one false alarm per full-frame area, \numrange{22}{35} at two,
\numrange{18}{28} at three and \numrange{14}{24} at five. Over these four
cells and RT-DETR-L on the large crop the altitude follows
$H \propto \text{budget}^{\alpha}$ with $\alpha$ between \num{0.24} and
\num{0.62}, about \num{0.4} on average, so a fourfold budget projects to
about three quarters more altitude. Close to the ceilings the size of the
budget therefore matters strongly, and it also decides whether a detector
reaches the target at all. The point estimates of \cref{tab:fp-sensitivity}
carry no bootstrap interval.

\begin{table}[htbp]
  \centering
  \small
  \setlength{\tabcolsep}{5pt}
  \caption{\textbf{What the false-alarm budget decides.} Each cell is the required
           longest box edge in \emph{sensor} pixels and the flight altitude it
           implies, at the conservative \SI{17}{\micro\metre} pitch and the
           reported assumption of \cref{sec:altitude}
           ($X_{\mathrm{p}} = \SI{1.70}{\metre}$), at a recall of \num{0.7}
           and $\text{IoU} \geq \num{0.1}$, the dot of
           \cref{fig:p-req-forest-r80} evaluated at four budgets of false
           alarms per full-frame area. The \num{3} column is the one the body
           reports. A dash marks a cell whose fitted curve does not reach
           \num{0.7} within the observed sizes at that budget or whose
           ceiling lies below it. Point estimates
           without bootstrap intervals.}
  \label{tab:fp-sensitivity}
  \tableinlined{%
    \begin{tabular}{l l cccc}
    \toprule
    & & \multicolumn{4}{c}{False alarms per full-frame area} \\
    \cmidrule(lr){3-6}
    Model & Pre-resize res. & {1} & {2} & {3} & {5} \\
    \midrule
    YOLOv8m & Full frame & 32 / 90 & 23 / 125 & 20 / 146 & 17 / 166 \\
     & Large crop & 30 / 96 & 23 / 127 & 20 / 143 & 17 / 172 \\
     & Native crop & 30 / 97 & 19 / 151 & 15 / 188 & {--} \\
    \midrule
    YOLO26m & Full frame & 51 / 56 & 35 / 82 & 28 / 102 & 24 / 122 \\
     & Large crop & 38 / 76 & 22 / 129 & 18 / 158 & 14 / 200 \\
     & Native crop & {--} & 26 / 112 & 20 / 143 & 17 / 169 \\
    \midrule
    RT-DETR-L & Full frame & 455 / 6 & 60 / 48 & 52 / 55 & 42 / 68 \\
     & Large crop & 41 / 70 & 36 / 81 & 32 / 90 & 28 / 104 \\
     & Native crop & {--} & 34 / 85 & 26 / 111 & 20 / 142 \\
    \midrule
    RetinaNet & Full frame & {--} & {--} & {--} & {--} \\
     & Large crop & {--} & {--} & {--} & {--} \\
     & Native crop & {--} & {--} & {--} & {--} \\
    \midrule
    Faster R-CNN & Full frame & {--} & {--} & {--} & {--} \\
     & Large crop & {--} & {--} & {--} & 43 / 67 \\
     & Native crop & {--} & {--} & {--} & {--} \\
    \midrule
    FCOS & Full frame & {--} & {--} & {--} & {--} \\
     & Large crop & {--} & {--} & {--} & 45 / 65 \\
     & Native crop & {--} & {--} & {--} & 38 / 77 \\
    \bottomrule
\end{tabular}%
  }{%
    \fbox{\parbox[c][0.16\linewidth][c]{0.96\linewidth}{\centering
      \textbf{Table not built yet:}
      \texttt{tables/table\_fp\_sensitivity\_freeceil.tex}\\[0.4em]
      Run \texttt{src/scripts/plots/rebuild\_free\_ceiling.py}, then
      \texttt{./script/fetch\_figure.sh out/table\_fp\_sensitivity\_freeceil.tex}}}%
  }
\end{table}

\FloatBarrier

\section{From Required Size to Sensor Pixels}
\label{sec:app-conversion}

$p_{\mathrm{req}}$ (\cref{sec:operating-point}) arrives as a percentage of
$\sqrt{w_{\mathrm{img}} h_{\mathrm{img}}}$ on a downscaled input. The three
conversions of \cref{eq:hreq} take it to \cref{eq:altitude}, and each is a modelling
decision rather than a unit change.
First, percentage to input pixels. Multiplying $p_{\mathrm{req}}/100$ by that
geometric mean, taken as the median over the boxes of the variant, returns
$\sqrt{\text{area}}$ in input pixels.
Second, $\sqrt{\text{area}}$ to the longest box edge $l$, by the ratio
$r = l / \sqrt{\text{area}}$ of the boxes themselves. The longest edge and not
the height is taken, because a person seen lengthwise may lie across the frame,
and about a fifth of the test boxes are wider than tall. Skipping this step,
which reads $\sqrt{\text{area}}$ as though it were the longest edge, understates
$h_{\mathrm{req}}$ by exactly $r$ and so inflates $H_{\max}$ by the same
factor. For a nominal aspect ratio of \num{1}:\num{3} the ratio would be $\sqrt{3}
\approx \num{1.73}$, an altitude too high by \SI{73}{\percent}. That
nominal value is not substituted either. $r$ is measured, as the median over
ground-truth boxes within \SI{25}{\percent} of $p_{\mathrm{req}}$. A standing
aspect has no reason to hold on this data. It is filmed obliquely from elevated
platforms and contains people in atypical poses, so the enclosing box is
consistently squarer than a standing person would give.
Third, input pixels to sensor pixels, by the downscale factor $k$ of the
variant, \num{3.2}, \num{2} and \num{1} for the full frame,
the large crop and the native crop. This step
makes the pitch applicable. All three variants are crops of the same
\num{2048}$\times$\num{1536} captures (\cref{sec:dataset}), each rescaled to the
common input, so $k$ returns every measurement to that one sensor grid.
A sensor pixel in $h_{\mathrm{req}}$ is therefore a pixel of the
\num{2048}$\times$\num{1536} MicroScan grid, half a detector element across.
Without it the variants would sit on three different pixel scales and no single pitch
would describe them. $k$ is derived from the image dimensions of each variant,
not tabulated, and width and height must yield the same value. If they do not, the variant was not
scaled uniformly and the chain of \cref{sec:altitude} does not hold for it.

\FloatBarrier

\section{The Same Requirement in Other Cameras}
\label{sec:app-cameras}

\paragraph{Which variant belongs to which camera} A camera's output is scaled
to the ${\sim}640$\,px detector input, so its downscale factor is
$k = \text{native width} / 640$, the same factor the variants are built
with. Each camera is read against the variant whose factor lies nearest, so a
camera delivering \num{1280}$\times$\num{1024} is read against the
large crop row and the VarioCAM without MicroScan, at
$k = \num{1.6}$, against the same row.

\paragraph{What decides a camera is $f/\text{pitch}$, not the pitch} The
altitude of \cref{eq:altitude} is proportional to $f/\text{pitch}$, the number
of sensor pixels an angle subtends. The Zenmuse H30T has the same
\SI{12}{\micro\metre} elements as the Mavic 3T but \num{2.6} times the focal
length, and it thereby exceeds even the \SI{17}{\micro\metre} camera of the
recordings, with an $f/\text{pitch}$ of \num{2000} against \num{1765}. Sorting thermal cameras by
pixel pitch reverses the ranking. Format, pitch, aperture and field of
view are manufacturer specifications, and so are the focal lengths of the H30T
and the Autel~\citep{autelroboticsEVOIIDual2026}. Two focal lengths are not
published and are derived. For the Mavic 3T, DJI states \SI{9.1}{\milli\metre}
for the same module in the Matrice 30T, which matches its
\SI{40}{\milli\metre} equivalent to \SI{0.1}{\percent}. Its diagonal field of
view would imply \SI{7}{\percent} less, and the paraxial value is used because
the projection of \cref{sec:altitude} is paraxial. For the Matrice
4T~\citep{djiMatrice4T2026}, field of view and equivalent give
\SI{11.87}{\milli\metre} and \SI{12.05}{\milli\metre}, and
\SI{12.0}{\milli\metre} is used.

\begin{table}[htbp]
  \centering
  \footnotesize
  \setlength{\tabcolsep}{1.4pt}
  \caption{\textbf{Projected planning values per thermal camera} for YOLOv8m,
           YOLO26m and RT-DETR-L at a recall of \num{0.7}, three false alarms
           per full-frame area and $\text{IoU} \geq \num{0.1}$. Each range spans
           the three detectors at the pre-resize resolution whose downscale
           factor matches the camera (\cref{sec:app-cameras}), at the pitch of
           the physical detector element. $H_{\max}$, $W_{\max}$ and the GSD
           follow \cref{eq:altitude,eq:coverage} for a person seen lengthwise
           at \SI{1.70}{\metre} at the edge of the frame, with each camera's
           own edge angle. $H_{\text{nadir}}$ is the altitude of
           \cref{eq:altitude} for a standing person seen from directly above,
           with a shoulder width of \SI{0.50}{\metre}. The values in
           parentheses run from the lowest lower end to the highest upper end
           of the three \SI{95}{\percent} intervals of the requirement. The
           last column is $H_{\max}$ at one false alarm per full-frame
           area, as point estimates over the detectors whose matching cell
           has a requirement at that budget. A single value stems from one
           detector.}
  \label{tab:cameras}
  \tableinlined{%
    \begin{adjustbox}{max width=\linewidth}%
    \begin{tabular}{l c c c c c c c}
    \toprule
    & & & \multicolumn{4}{c}{3 FP per full-frame area} & 1 per area \\
    \cmidrule(lr){4-7}\cmidrule(lr){8-8}
    Camera & Format & $f/\text{pitch}$ & $H_{\max}$ [m] & $H_{\text{nadir}}$ [m] & $W_{\max}$ [m] & GSD [cm] & $H_{\max}$ [m] \\
    \midrule
    DJI Mavic 3T, Matrice 30T & 640$\times$512 & 758 & 46--77 (13--117) & 13--23 & 39--65 & 6.0--10.2 & 40 \\
    DJI Matrice 4T & 640$\times$512 & 1000 & 62--105 (18--160) & 18--31 & 40--67 & 6.2--10.5 & 55 \\
    Autel EVO II Dual 640T & 640$\times$512 & 1083 & 68--115 (20--174) & 20--34 & 40--68 & 6.3--10.6 & 60 \\
    InfraTec VarioCAM HD & 1024$\times$768 & 1765 & 90--158 (33--208) & 27--47 & 52--92 & 5.1--9.0 & 70--96 \\
    DJI Zenmuse H30T & 1280$\times$1024 & 2000 & 102--178 (37--234) & 30--52 & 65--114 & 5.1--8.9 & 79--108 \\
    \bottomrule
\end{tabular}%
    \end{adjustbox}%
  }{%
    \fbox{\parbox[c][0.16\linewidth][c]{0.96\linewidth}{\centering
      \textbf{Table not built yet:}
      \texttt{tables/table\_cameras.tex}\\[0.4em]
      Run \texttt{src/scripts/make\_table\_requirement.py}, then
      \texttt{./script/fetch\_figure.sh out/table\_cameras.tex}}}%
  }
\end{table}

\FloatBarrier

\section{Robustness of the Sensor-Pixel Reading and of the Target Recall}
\label{sec:app-robust}

For each of YOLOv8m, YOLO26m and RT-DETR-L, one curve
$R = c\,\sigma(\beta_0 + \beta_1 \log x)$ is fitted by maximum likelihood to
whether each ground-truth box of all three pre-resize resolutions is found at
its operating point (\cref{tab:scale-test}). The size $x$ is the longest box
edge, once in sensor pixels and once in input pixels. Both curves have three
parameters, so the difference $\Delta\ell$ of their log-likelihoods compares
them directly, and $\Delta\ell > 0$ favours the sensor pixels. Under three
false alarms per full-frame area the sensor pixels fit better for YOLOv8m and
YOLO26m in about four of five replicates, with intervals that include zero,
and for RT-DETR-L neither size fits better. Under three false alarms per image
the input pixels fit better, clearly for RT-DETR-L. The intervals stem from
\num{300} cluster bootstrap replicates over recording sequences, and the
share of replicates with $\Delta\ell > 0$ is given beside them. Separate
curves per pre-resize resolution, with nine parameters, raise the
log-likelihood over the single curve in sensor pixels by \numrange{7}{36}
units under the budget per area and over the single curve in input pixels by
\numrange{28}{33} units.

\begin{table}[htbp]
  \centering
  \small
  \setlength{\tabcolsep}{5pt}
  \caption{\textbf{Log-likelihood difference $\Delta\ell$ between one recall
           curve over the longest box edge in sensor pixels and one in input
           pixels, fitted to all three pre-resize resolutions at once.}
           $\text{IoU} \geq \num{0.1}$, seeds pooled. Values in parentheses
           are \SI{95}{\percent} cluster bootstrap intervals over recording
           sequences, \num{300} replicates. \emph{Share} is the fraction of
           replicates with $\Delta\ell > 0$.}
  \label{tab:scale-test}
  \begin{tabular}{l c c c c}
    \toprule
    & \multicolumn{2}{c}{Budget per full-frame area} & \multicolumn{2}{c}{Budget per image} \\
    \cmidrule(lr){2-3}\cmidrule(lr){4-5}
    Model & $\Delta\ell$ & Share $>0$ & $\Delta\ell$ & Share $>0$ \\
    \midrule
    YOLOv8m & $18$ ($-21$ to $93$) & 0.79 & $-25$ ($-93$ to $77$) & 0.24 \\
    YOLO26m & $21$ ($-15$ to $108$) & 0.77 & $-36$ ($-122$ to $86$) & 0.26 \\
    RT-DETR-L & $-2$ ($-42$ to $102$) & 0.53 & $-105$ ($-249$ to $18$) & 0.03 \\
    \bottomrule
\end{tabular}
\end{table}

\Cref{tab:target-sensitivity} gives the required size at recalls of
\numlist{0.60;0.65;0.70}. A higher target would lie at or above the
ceilings. The requirement grows with the target, from \numrange{12}{28} to
\numrange{15}{52} sensor pixels. The native crop needs \numrange{0.58}{0.87}
of the full frame requirement at \num{0.60} and \numrange{0.50}{0.78} at
\num{0.70}. The steepest rise belongs to RT-DETR-L on the full frame, from
\num{28} to \num{52} sensor pixels, whose curve rises slowest.

\begin{table}[htbp]
  \centering
  \small
  \setlength{\tabcolsep}{5pt}
  \caption{\textbf{Required longest box edge in sensor pixels at three target
           recalls.} Three false alarms per full-frame area,
           $\text{IoU} \geq \num{0.1}$, seeds pooled, point estimates. Leading
           zeros of the ceiling are omitted.}
  \label{tab:target-sensitivity}
  \begin{tabular}{l l c c c c}
    \toprule
    & & & \multicolumn{3}{c}{Edge at recall [px]} \\
    \cmidrule(lr){4-6}
    Model & Pre-resize res. & Ceiling $c$ & 0.60 & 0.65 & 0.70 \\
    \midrule
    YOLOv8m & Full frame & .76 & 15 & 17 & 20 \\
     & Large crop & .77 & 15 & 17 & 20 \\
     & Native crop & .75 & 12 & 13 & 15 \\
    \midrule
    YOLO26m & Full frame & .75 & 16 & 20 & 28 \\
     & Large crop & .76 & 14 & 15 & 18 \\
     & Native crop & .73 & 14 & 16 & 20 \\
    \midrule
    RT-DETR-L & Full frame & .74 & 28 & 36 & 52 \\
     & Large crop & .76 & 23 & 26 & 32 \\
     & Native crop & .74 & 16 & 19 & 26 \\
    \bottomrule
\end{tabular}
\end{table}

\FloatBarrier

\section{Missed Large Persons}
\label{sec:app-misses}

The breakdown covers ground-truth boxes with a longest edge of at least
\num{40} sensor pixels, at three false alarms per full-frame area and
$\text{IoU} \geq \num{0.1}$, for YOLOv8m, YOLO26m and RT-DETR-L with seeds
and pre-resize resolutions pooled. The fifth of the recording sequences with
the most misses carries \SIrange{83}{84}{\percent} of them. Per sequence, the
median recall on these persons is \numrange{0.82}{0.85}, the tenth percentile
no more than \num{0.11} and the ninetieth \numrange{0.98}{1.00}. YOLOv8m and
YOLO26m produce no prediction for \SIrange{19}{21}{\percent} of the large
persons, whereas RT-DETR-L leaves \SI{23}{\percent} of them below its
operating threshold. Persons lying across the frame are found at a recall of
\numrange{0.83}{0.84}, upright persons at \numrange{0.69}{0.73} and persons
cut by the frame border at \numrange{0.69}{0.72}.

\FloatBarrier

\section{Detectors Applied at Another Training Scale}
\label{sec:app-cross}

Each detector of YOLOv8m, YOLO26m and RT-DETR-L is applied to the test splits
of all three pre-resize resolutions of its seed, which hold the same recording
sequences (\cref{tab:cross-resolution}). The budget follows the area of the
test split, three false alarms per full-frame area, and the requirement is
read at a recall of \num{0.7} as in the body. On the native crop only the
detector trained there reaches the target. Detectors trained on the full frame
or the large crop saturate on the native crop at \numrange{0.58}{0.70}. On the
full frame a detector trained on the native crop saturates at
\numrange{0.66}{0.70} and does not reach the target either. A detector trained
on the large crop needs \numrange{31}{47} sensor pixels on the full frame
instead of \numrange{20}{52}, more for the YOLO detectors and slightly fewer
for RT-DETR-L. On the large crop the detectors from the neighbouring
resolutions need \numrange{17}{41} sensor pixels instead of \numrange{18}{32},
up to \SI{60}{\percent} more and in one case fewer.

\begin{table}[htbp]
  \centering
  \small
  \setlength{\tabcolsep}{5pt}
  \caption{\textbf{Required longest box edge in sensor pixels, with input
           pixels in parentheses, when a detector trained on one pre-resize
           resolution is applied to the test split of another.} Rows are the
           training resolution, columns the test split of the same seed. Three
           false alarms per full-frame area of the test split,
           $\text{IoU} \geq \num{0.1}$, recall \num{0.7}, seeds pooled. Bold
           marks the detector tested on its own resolution. A dash marks a
           cell whose ceiling lies below \num{0.7}. Point
           estimates without bootstrap intervals.}
  \label{tab:cross-resolution}
  \begin{adjustbox}{max width=\linewidth}
  \begin{tabular}{l l c c c}
    \toprule
    & & \multicolumn{3}{c}{Evaluated on pre-resize resolution} \\
    \cmidrule(lr){3-5}
    Model & Trained on & Full frame & Large crop & Native crop \\
    \midrule
    YOLOv8m & Full frame & \textbf{20 (6)} & 17 (8) & {--} \\
     & Large crop & 31 (10) & \textbf{20 (10)} & {--} \\
     & Native crop & {--} & 27 (14) & \textbf{15 (15)} \\
    \midrule
    YOLO26m & Full frame & \textbf{28 (9)} & 27 (13) & {--} \\
     & Large crop & 32 (10) & \textbf{18 (9)} & {--} \\
     & Native crop & {--} & 29 (15) & \textbf{20 (20)} \\
    \midrule
    RT-DETR-L & Full frame & \textbf{52 (16)} & 41 (21) & {--} \\
     & Large crop & 47 (15) & \textbf{32 (16)} & {--} \\
     & Native crop & {--} & 37 (18) & \textbf{26 (26)} \\
    \bottomrule
\end{tabular}
  \end{adjustbox}
\end{table}

\FloatBarrier

\section{Detectors Applied to Other Thermal UAV Datasets}
\label{sec:app-external}

The projection of \cref{sec:rq3} carries a requirement measured with one
camera to others. A check without retraining applies the detectors trained on
the native crop to seven thermal UAV datasets (\cref{tab:external}). The first
is the AIResQ Benchmark~\citep{buttner2025airesqbenchmark}, \num{1988} frames
from search and rescue operations recorded with DJI thermal cameras, among
them the Mavic 3T of \cref{tab:cameras}. Its \num{1280}$\times$\num{1024}
frames are the super-resolution mode of the Mavic 3T, so each image pixel
counts as half a sensor pixel. The other six datasets come from other groups.
Each detector
keeps the threshold it has at the operating point of the body on the AIResQ
test split, as a team would set the threshold once and then fly. The
requirement is read at a recall of \num{0.7} with a match at
$\text{IoU} \geq \num{0.1}$. The bootstrap clusters are recording runs derived
from the file names. Where the sensor is unknown, the edge is given in image
pixels.

On the AIResQ Benchmark the requirement agrees with the native crop. YOLOv8m,
YOLO26m and RT-DETR-L need \num{20}, \num{22} and \num{27} sensor pixels
against \num{15}, \num{20} and \num{26} on AIResQ, and the intervals overlap.
On NII-CU the detectors find seven in ten persons already on the smallest
boxes. On HIT-UAV and WiSARD they need \numrange{1.4}{3} times as many sensor
pixels as on the native crop, and on POP \numrange{29}{55} image pixels. On
BIRDSAI the three detectors disagree widely. On RGBTDronePerson none of them
reaches the target, and their ceilings lie at \numrange{0.50}{0.66}. A loss on
foreign data does not separate the optics of a camera from the domain of a
dataset, its scenes, seasons and annotation style. The agreement on the
AIResQ Benchmark supports the projection for the cameras of \cref{tab:cameras}, and
the spread across the public datasets shows how far a requirement measured in
one domain can move in another.

\begin{table}[htbp]
  \centering
  \small
  \setlength{\tabcolsep}{4pt}
  \caption{\textbf{Required longest box edge at a recall of \num{0.7} when
           the detectors trained on the native crop are applied to other
           thermal UAV datasets without retraining.} Threshold of the
           operating point of the body on the AIResQ test split,
           $\text{IoU} \geq \num{0.1}$, seeds pooled. Format is the median
           frame size, Empty the share of frames without a person and Boxes
           the number of ground-truth boxes. Values in parentheses are
           \SI{95}{\percent} cluster bootstrap intervals over recording runs
           derived from the file names. An asterisk marks a dataset whose
           sensor is unknown, with the edge in image pixels. A value after
           $<$ marks a cell whose recall exceeds \num{0.7} already on the
           smallest tenth of the boxes, and a dash a cell whose curve does not
           reach \num{0.7}, with its ceiling in parentheses. On the AIResQ
           native crop the three detectors need \num{15}, \num{20} and
           \num{26} sensor pixels (\cref{tab:requirement}).}
  \label{tab:external}
  \begin{adjustbox}{max width=\linewidth}
  \begin{tabular}{l c r r r c c c}
    \toprule
    & & & & & \multicolumn{3}{c}{Longest box edge at recall 0.7 [px]} \\
    \cmidrule(lr){6-8}
    Dataset & Format & Frames & Empty & Boxes & YOLOv8m & YOLO26m & RT-DETR-L \\
    \midrule
    AIResQ Benchmark~\citep{buttner2025airesqbenchmark} & 1280$\times$1024 & \num{1988} & \SI{16}{\percent} & \num{2643} & 20 (13--38) & 22 (12--47) & 27 (17--45) \\
    NII-CU~\citep{speth2022niicu}$^{*}$ & 995$\times$560 & \num{9018} & \SI{27}{\percent} & \num{23037} & 12 (11--13) & $<$16 & $<$16 \\
    HIT-UAV~\citep{suo2023hituav} & 640$\times$512 & \num{2866} & \SI{41}{\percent} & \num{12312} & 28 (19--46) & 42 (26--74) & 35 (28--65) \\
    POP~\citep{song2025pop}$^{*}$ & 1280$\times$1024 & \num{8768} & \SI{0}{\percent} & \num{26811} & 29 (24--38) & 35 (29--51) & 55 (45--74) \\
    WiSARD~\citep{broyles2022wisard} & 640$\times$512 & \num{24084} & \SI{43}{\percent} & \num{27544} & 33 (19--67) & 60 (24--216) & 56 (36--93) \\
    BIRDSAI~\citep{bondi2020birdsai} & 700$\times$321 & \num{7989} & \SI{0}{\percent} & \num{12531} & 15 (13--31) & 36 (15--52) & 69 \\
    RGBTDronePerson~\citep{zhang2023rgbtdroneperson} & 640$\times$512 & \num{6125} & \SI{3}{\percent} & \num{60258} & {--} (.64) & {--} (.66) & {--} (.50) \\
    \bottomrule
\end{tabular}
  \end{adjustbox}
\end{table}

\FloatBarrier

\section{Split by Single Frames versus Split by Sequence}
\label{sec:app-split}

An earlier version of the experiments assigned single frames, not recording
sequences, to training, validation and test, with all crops of a frame in the
same split. Consecutive frames of a sequence were recorded \SI{10}{\second}
apart and show the same persons in the same scene, and on that split
\SI{94}{\percent} of the test boxes had such a neighbour in the training split.
\Cref{tab:split-contrast} evaluates YOLOv8m, YOLO26m and RT-DETR-L of both
splits with the definitions of the body. On the frame split the ceilings lie
at \numrange{0.90}{0.96}, on the sequence split at \numrange{0.73}{0.77}, lower
by \numrange{0.14}{0.21} in every cell. With the higher ceilings the frame
split reaches a recall of \num{0.7} earlier, at \numrange{9}{15} instead of
\numrange{15}{52} sensor pixels. On the large crop the frame-split curves of
YOLOv8m and YOLO26m lie above \num{0.7} already at the smallest sizes, so no
requirement can be read there.

\begin{table}[htbp]
  \centering
  \small
  \setlength{\tabcolsep}{5pt}
  \caption{\textbf{Fitted ceiling and required longest box edge in sensor
           pixels on a split by single frames and on the split by recording
           sequence.} Three false alarms per full-frame area,
           $\text{IoU} \geq \num{0.1}$, edge at a recall of \num{0.7}, seeds
           pooled. Point estimates without bootstrap
           intervals. Leading zeros of the ceiling are omitted.}
  \label{tab:split-contrast}
  \begin{adjustbox}{max width=\linewidth}
  \begin{tabular}{l l c c c c}
    \toprule
    & & \multicolumn{2}{c}{Ceiling $c$} & \multicolumn{2}{c}{Edge at recall 0.7 [px]} \\
    \cmidrule(lr){3-4}\cmidrule(lr){5-6}
    Model & Pre-resize res. & Frame split & Sequence split & Frame split & Sequence split \\
    \midrule
    YOLOv8m & Full frame & .96 & .76 & 11 & 20 \\
     & Large crop & .95 & .77 & {--} & 20 \\
     & Native crop & .90 & .75 & 13 & 15 \\
    \midrule
    YOLO26m & Full frame & .94 & .75 & 11 & 28 \\
     & Large crop & .96 & .76 & {--} & 18 \\
     & Native crop & .90 & .73 & 15 & 20 \\
    \midrule
    RT-DETR-L & Full frame & .95 & .74 & 12 & 52 \\
     & Large crop & .96 & .76 & 9 & 32 \\
     & Native crop & .95 & .74 & 13 & 26 \\
    \bottomrule
\end{tabular}
  \end{adjustbox}
\end{table}

\FloatBarrier
\bibliography{ResolutionInvestigation}

\end{document}